\documentclass[journal, twoside, web, a4paper,fleqn]{cas-dc}
\usepackage{cite}
\usepackage{amsmath,amssymb,amsfonts}
\usepackage{algorithmic}
\usepackage{graphicx}
\usepackage{textcomp}
\usepackage{setspace}
\usepackage{enumerate}
\usepackage{times}
\usepackage{url}
\usepackage{graphicx}
\usepackage{subfigure}
\usepackage{amsmath}
\usepackage{amssymb}
\usepackage{multirow}
\usepackage{nicefrac}
\usepackage{hyperref}
\usepackage{verbatim}    
\usepackage[morefloats=36]{morefloats}
\usepackage{flafter}  
\usepackage[section]{placeins}
\hypersetup{
	colorlinks=true,
	linkcolor=blue,
	filecolor=magenta,      
	urlcolor=cyan,
}

\usepackage[numbers]{natbib}

\def\tsc#1{\csdef{#1}{\textsc{\lowercase{#1}}\xspace}}
\tsc{WGM}
\tsc{QE}
\tsc{EP}
\tsc{PMS}
\tsc{BEC}
\tsc{DE}

\ExplSyntaxOn
\cs_gset:Npn \__first_footerline:
  {
    \group_begin:
    \small
    \sffamily \__short_authors: :~
    { \rmfamily \itshape Preprint, ~originally ~2021 }
    \group_end:
  }
\ExplSyntaxOff

\begin{document}
\let\WriteBookmarks\relax
\shorttitle{E-NeuroNet}
\shortauthors{Oberoi et~al.}

\title [mode = title]{E-NeuroNet: An Efficient 3D Convolutional Neural Network for Fast and Accurate Segmentation of Neuroimages}                      


\tnotetext[1]{Originally prepared in 2021; archived on arXiv in 2026 without content changes. This work was supported in part by 
 WIPRO-GE Collaborative Laboratory on Artificial Intelligence in Healthcare and Medical Imaging, Ricoh Innovation through Ricoh M.Tech. Fellowship, and Shell-CDS Collaborative Program.}

\author[1,2]{Gaurav Oberoi}
\fnmark[2]

\credit{Conceptualization of this study, Methodology, Software}

\address[1]{AI Garage, Cyber and Intelligence Solutions, Mastercard, Gurugram 122 002 India}

\author[2]{Uma S. Ranjan}

\credit{Data curation, Writing - Original draft preparation}

\address[2]{Department of Computational and Data Sciences (CDS), Indian Institute of Science (IISc), Bangalore 560 012 India}


\author[2]{Phaneendra K. Yalavarthy}[orcid=0000-0003-4810-352X]
\cortext[Phaneendra K. Yalavarthy]{Corresponding author}
\cormark[1]
\ead{yalavarthy@iisc.ac.in} 

\author
{Alzheimer's Disease Neuroimaging Initiative}
\fnmark[1]


\fntext[fn1]{Data used in preparation of this article were obtained from the Alzheimer's Disease
Neuroimaging Initiative (ADNI) database (\url{adni.loni.usc.edu}). As such, the investigators
within the ADNI contributed to the design and implementation of ADNI and/or provided data
but did not participate in analysis or writing of this report. A complete listing of ADNI
investigators can be found at: \url{http://adni.loni.usc.edu/wp-content/uploads/how_to_apply/ADNI_Acknowledgement_List.pdf}. }
\fntext[fn2]{The research presented in this manuscript was carried out while Gaurav Oberoi was at the Department of Computational and Data Sciences (CDS), Indian Institute of Science (IISc), Bangalore, as part of his M.Tech.\ work. The listed affiliation reflects the author's position at the time the manuscript was prepared in 2021.}


\begin{abstract}
\noindent\textit{Note: This manuscript was originally prepared in 2021 and is being posted to arXiv now as an open-source archival record. No content changes have been made from the 2021 version.}\par\vspace{0.5em}
Brain image parcellation is an important pre-requisite for volumetric analysis of brain structures for both diagnostic and therapeutic investigations. Manual parcellation of these structures is a tedious and time consuming task and led to development of many automated methods. The most popular tool for automatic parcellation in clinical and pre-clinical research is FreeSurfer.  However, FreeSurfer is computationally intensive, and relies on a single atlas. Alternatives based on Deep learning methods have been used with great success in several segmentation tasks. Most existing deep learning based methods for volumetric brain segmentation use Convolutional Neural Networks (CNNs) on either two-dimensional (2D) slices or three-dimensional (3D) patches. 3D CNNs suffer from memory and computation complexity and are difficult to train on currently available GPUs. Further, such 3D CNNs require a large amount of annotated data which makes them difficult to train. In this work, we propose a novel fully 3D CNN architecture, the E-NeuroNet, with reduced memory, computational, and annotated data requirements. This network utilizes a deep residual learning-based method, via 3D encoder-decoder extension to the well known 2D encoder architecture of ResNeXt. It also incorporates summation of coarse level skip connection features to the fine level features instead of concatenation or max-pooling. These lead to significantly fewer trainable parameters while enabling contextual information along all three dimensions of the image. We show that the network requires only 17.2GB of memory and can produce parcellation under 1 second on a standard GPU and under 1 minute on a standard CPU.
We also demonstrate that the E-NeuroNet has superior generalization and robustness to image noise, contrast, resolution, sample age group and distortion in the brain structures as compared to slice-based counterparts. We address the challenge of requirement of high quality annotated data by deploying data augmentation strategy based on image registration and show that it performs better than the standard elastic deformation based augmentation strategy. The E-NeuroNet source-code is available as open-source at:  \url{https://github.com/oberoigaurav/eneuronet}.
\end{abstract}

\begin{graphicalabstract}
\vspace*{\fill}
\includegraphics[width=\linewidth]{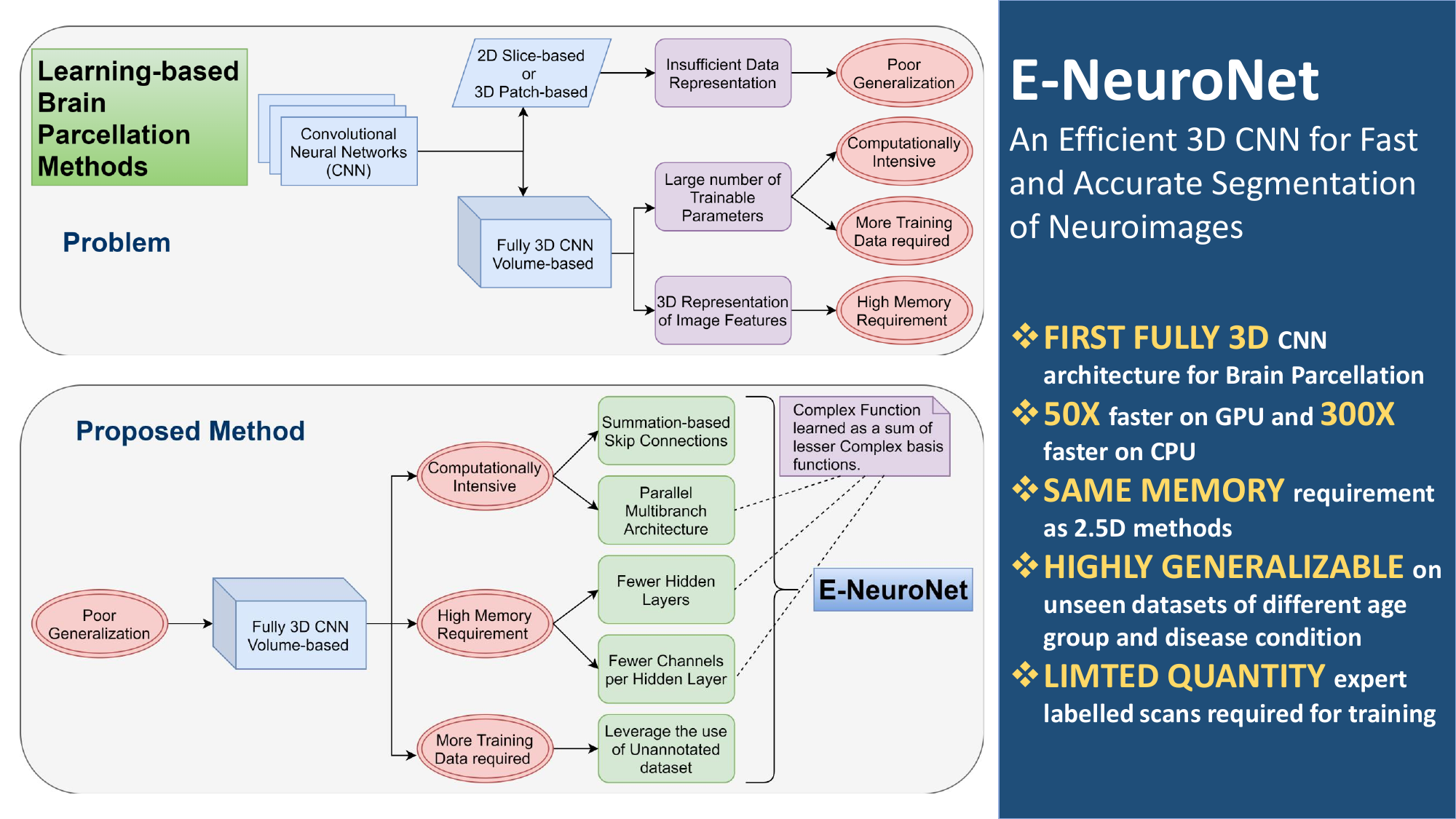}
\vspace*{\fill}
\end{graphicalabstract}

\begin{highlights}

\item The first fully 3D convolution architecture for brain parcellation, which is able to learn from complete 3D geometry of the brain.

\item 3D multi-branch residual learning architecture  $50\times$ faster (taking less than a second) on a GPU and $300\times$ faster (taking less than a minute) on a CPU, when compared to the baseline brain parcellation methods.

\item  Reduced memory requirement by more than $2\times$ compared to previous fully 3D convolution methods. The memory requirement is same as that for the 2D CNN based methods which enables training on any standard GPU.

\item Additional regularization leading to superior generalization on unseen datasets of different age distribution and disease conditions, without additional fine-tuning. 

\item Novel registration-based data augmentation technique which leverages the use of unannotated dataset during training, reducing the dependence on high fidelity annotated data and allowing the network to learn using limited quantity of ground truth.


\vspace*{\fill}
\end{highlights}


\maketitle

\section{Introduction}

\label{intro}
Parcellation of brain from T1 weighted Magnetic Resonance Imaging (MRI) {scans} is an important prerequisite for volumetric analysis and has applications in several areas such as characterization of Alzheimer's disease and stroke, as well as in radiation therapy planning and neurosurgery. 

The large number of brain structures (more than thirty) make manual parcellation tedious and time-consuming even for the experts. Automated methods of brain parcellation are based on atlas \cite{atlasreview2011}, \cite{he2008comparative} and with recent developments utilizing deep-learning \cite{wachinger2018deepnat}, \cite{roy2019quicknat}, \cite{henschel2020fastsurfer}. 

Atlas-based methods rely on a well-constructed atlas based either on a single subject, or a probabilistic atlas constructed from normal individuals or those with a specific disease. The generalization across subjects had been challenging for these atlas based methods in comparison to fully data driven deep learning based methods \cite{wachinger2018deepnat}, \cite{roy2019quicknat}.  

The early use of deep learning  was in the field of Computer Vision
with a focus on increasing accuracy while reducing the number of trainable  parameters \cite{krizhevsky2012imagenet, simonyan2014very, googlenet}. {In medical imaging domain,} Ronneberger et al. \cite{unet} in 2015 presented U-Net for segmentation of neuronal structures in electron microscopy stacks and cell segmentation in light microscopy images. This 2-D architecture was based on an encoder-decoder setup, and utilizes smooth elastic geometric deformations for data augmentation. {Subsequently in 2016, 3D U-Net \cite{cciccek20163dunet} and V-Net \cite{milletari2016vnet} architectures were proposed for the volumetric segmentation of 3D medical images.}

Specific to neuroimaging, Wachinger et al. \cite{wachinger2018deepnat} presented DeepNAT in 2018, a 3D patch-based neural network for segmenting neuroanatomy within one hour on a GPU. This work utilized hierarchical segmentation, multi-task learning, spectral coordinates, and fully connected conditional random field (CRF) for accurately segmenting human brain into 25 classes. In 2019, Roy et al. \cite{roy2019quicknat} proposed QuickNAT, a 2D fully convolutional network for segmentation of neuroanatomy within 20 seconds on GPU, providing substantial improvement over  DeepNAT. 
The QuickNAT utilized densely connected network with a combination of pre-training on auxiliary labels and fine-tuning on manual labels. 

{In 2020,} Henschel introduced the FastSurfer \cite{henschel2020fastsurfer}, based on a modification of QuickNAT \cite{roy2019quicknat} architecture, to improve the time performance of FreeSufer \cite{freesurfer2}. FreeSurfer, an atlas based segmentation tool continues to be the most popular brain parcellation tool, and is widely used in pre-clinical and research setups.  FreeSurfer is computationally intensive with a run time of more than an hour to generate parcellation of 40 structures. 



FastSurfer incorporates local and global competition via
competitive dense blocks and competitive skip pathways. It also uses multi-slice information aggregation (2.5D) to incorporate neighbourhood slice information in the model.
The method achieves a Dice coefficient of 80-90\% on various datasets with a typical run time of 1 minute on general purpose graphics processing unit (GPU). The main limitation of FastSurfer is that it is unable to capture the complete 3D geometry of the cortex because it is based on 2D CNN architecture. A fully 3D method would be able to learn from the complete 3D neighborhood providing improved performance compared to FastSurfer in terms of accuracy and generalization performance. 

Current deep learning methods for 3D neuroanatomy (including DeepNAT, QuickNAT and FastSurfer) are restricted to 3D patch-based or 2D slice-based analysis to overcome computational and memory limitations \cite{unet}. These neglect the correlations that exist along the z-direction, resulting in incomplete representation of the 3-D structure, leading to sub-optimal results and poor generalization. Existing 3D methods for  medical volumes, such as 3D U-Net \cite{cciccek20163dunet} and  V-Net \cite{milletari2016vnet} provide higher accuracy and robustness than 2D methods, but are prohibitively memory intensive.

Among the architectures proposed for natural image classification such as AlexNet \cite{krizhevsky2012imagenet}, VGGNet \cite{simonyan2014very}, GoogLNet \cite{googlenet}, ResNet \cite{resnet}, ResNeXt \cite{canzianis}, it was
ResNeXt \cite{canzianis} that was shown to be the most efficient in terms of memory, accuracy and trainable parameters. ResNeXt is a multi-branch architecture similar to ResNet which was shown to perform better than ResNet in ImageNet-5K set and the COCO image classification detection challenge. In this work, we have proposed a brain parcellation architecture inspired from ResNeXt. We also provide an intuitive explanation of the efficacy of the ResNeXt in terms of the basis functions. 
 
One challenge for development of deep learning based methods for medical image segmentation is the availability of high quality labelled data. While availability of 3D imaging data is not an issue, creating annotations, especially of data corresponding to disease conditions, remains a challenge and requires time and manual expertise.   
Most available data is that of healthy individuals in a younger age group and deep networks trained on these do not generalize well to diseased conditions or a different age bracket. Moreover, manual segmentation of diseased anatomies to serve as training data {for disease conditions} needs higher expertise and tends to be expensive.

In this work, {we present a first fully 3D deep learning architecture for parcellation of neuroanatomy}, the E-NeuroNet, which is 
able to learn from complete 3D geometry of the brain. E-NeuroNet achieves a comparable segmentation accuracy with reference to segmentation produced by FreeSurfer and FastSurfer on test cases.

We show that the E-NeuroNet trained on a healthy and age-limited dataset, generalizes well to data corresponding to different disease conditions such as Autism, Alzheimer's or Schizophrenia spectrum disorder, without the need for further training or fine-tuning. 
We also show that E-NeuroNet is robust to changes in image contrast and resolution as well as changes in age-distribution of the test dataset.  

The E-NeuroNet is a fully 3D convolutional neural network with 80 layers with added advantage being highly efficient in terms both memory and computation compared to existing 3D architectures. The improvements in memory and computational efficiency were achieved by using multiple parallel CNN paths, inspired by 2D ResNeXt \cite{resnext}, and summation-based long-range skip connections. The proposed E-NeuroNet requires only 17.2GB of memory, which is within a standard GPU memory limit and produces segmentation under 1 second on GPU and less than 45 seconds on a CPU. This translates to being 300 times faster than current learning-based methods.

{Further, we present a superior data augmentation technique, which utilizes the unsupervised trained registration network DFNet \cite{dfnet} and leverage the use of unannotated dataset to generate natural deformation in the labelled training dataset.}
We show that this augmentation is superior to the current prevalent synthetic random elastic deformation based augmentation and helps in reducing the dependence on high fidelity annotated data. 

 The main contributions of this work are summarized below:
\begin{itemize}
    \item A new fully 3D deep-learning architecture for brain parcellation, the E-NeuroNet, 
    which learns from a complete 3D neighbourhood and is robust to changes in the properties of the imaging data.
    \item Lower memory requirement compared to the state-of-the-art brain parcellation techniques, enabling training on a standard GPU.
    \item An order of magnitude improvement in speed over state-of-the-art methods, taking less than a second on a GPU and less than a minute on a CPU.
    \item Superior generalization, where the network trained on normal healthy subject data, can generalize well to unseen datasets of different age distribution and disease conditions, without additional fine-tuning.
    \item Utilization of unannotated datasets for augmentation of training data by transferring segmentations from a limited quantity of high-quality expert labelled ground truth. 
\end{itemize}
\section{Methodology}
Medical Image Segmentation is a challenging task because of intensity heterogeneity in the images arising from  differences in scanner properties and population. Also, different anatomical structures have very low contrast in these images which is compounded with partial volume effects. These demand utilization of advanced computational methods to achieve acceptable accuracy.  

\begin{figure*}[!htbp]
	\centering
	\includegraphics[width=0.9\linewidth]{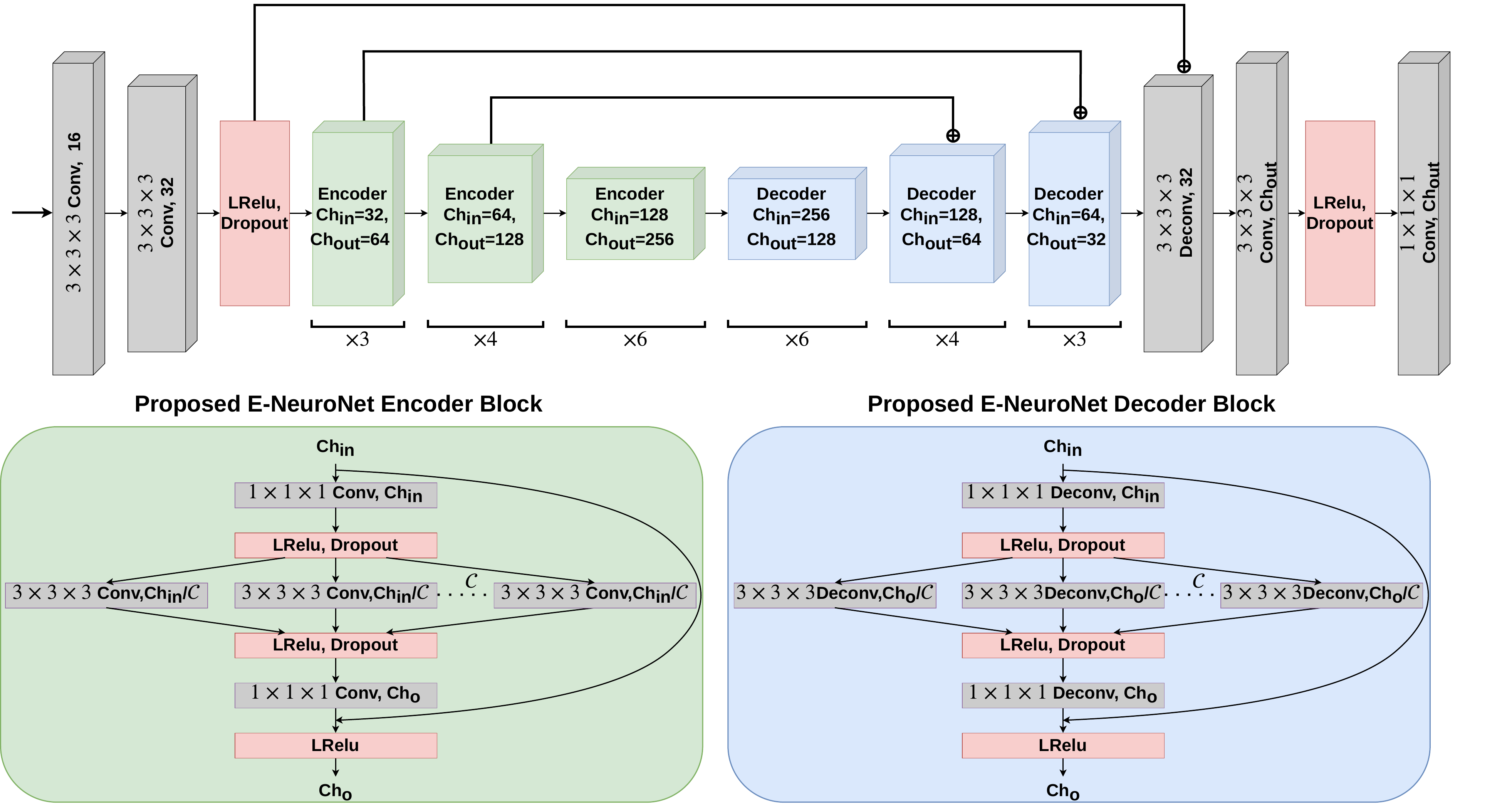}
	\caption{E-NeuroNet: An eighty Layer 3D CNN based ResNeXt Encoder-Decoder Architecture for Volumetric Segmentation. This network consists of a fully convolutional encoder, a fully deconvolutional decoder, with cardinality of 8, dropout of 0.8, no batch normalization and LeakyReLU activation. Additive skip connections were utilized instead of concatenative ones. The bottom row shows the detailed encoder and decoder blocks architecture.}
	\label{fig:architecture}
\end{figure*}

\subsection{Mathematical Background}
\label{sec:method_lbs_mb}

Let $\Omega \in \mathbb{R}^3$ be the image domain, and $I$ be a continuously differentiable image in $\Omega$. Then image segmentation, $S$ can mathematically be defined as the mapping, $ S: \mathnormal{p} \in \Omega \rightarrow S(\mathnormal{p}) \in \mathcal{K}$ where $\mathcal{K} = \{K^1,...,K^n \}$ is label space and $n$ are the number of labels. 
The optimal segmentation can be estimated by minimizing the energy function of the data fitting problem given by:
\begin{equation} \label{eq:optim_seg}
\phi^{\ast} = \underset{\phi}{\operatorname{\arg \min}}\; \;  \mathcal{L}(S, \hat{S}(I,\theta)) + \mathcal{R}(\theta)
\end{equation}
where, the first term $\mathcal{L}$ quantifies the difference between the actual segmentation $S$ and the  segmentation estimated by the model $\hat{S}$, and $\theta$ represents the model parameters. The second term $\mathcal{R}$ determines regularization of the network parameters, aimed at avoiding overfitting to the training data.

\subsection{E-NeuroNet Architecture}
\label{sec:method_rla}

The E-NeuroNet architecture has been based on a 3D residual learning block. The residual learning is also incorporated through a summation operation in long range skip connections. Coarse level features have been added to fine level features instead of the standard concatenation or max-pooling. This operation gives an optimal trade-off between efficiency and accuracy. Through the use of 3D architecture, we also achieve superior generalization performance. We further propose a way to overcome the data limitations of 3D analysis of medical volumes.

This section discusses in detail the architecture and design choices of proposed E-NeuroNet to overcome the challenges of 3D analysis of medical volumes.

\subsubsection{Residual Building Block}
\label{subsec:method_rla_rbb}

The survey of commonly used image classification architectures conducted by Canziani et al. \cite{canzianis} suggested that ResNet \cite{resnet} architecture is the most efficient one.  ResNet has a lesser memory footprint, fewer operations required for a single forward pass, fewer trainable parameters and higher accuracy compared to other standard architectures. Our work has been inspired by ResNeXt \cite{resnext}, a multi-branch architecture similar to, but more efficient than ResNet.

We modified the 2D ResNeXt building block to the 3D block by use of 3D CNNs. We created a 40 layer encoder in a fashion suggested by ResNeXt and then add a 40 layer decoder on top of that by using 3D Deconvolution. As our architecture is fully 3D, we have used fewer channels in the hidden layers in comparison to 2D ResNeXt.

An important parameter of ResNeXt module is the cardinality, $\mathcal{C}$, which is equal to number of branches in the ResNeXt module. 
Increasing the cardinality, decreases the number of trainable weights of CNN layers, leading to faster training.  
An increase of cardinality also has a higher effect than increase of the depth of the network on the model's accuracy \cite{resnext}. 

We interpret the efficacy of the ResNeXt in the following framework:
ResNeXt architecture learns the underlying basis functions of a complex nonlinear function, thereby allowing the network to learn easily with improved segmentation accuracy. 
The architecture can be represented mathematically in the form of basis functions as,
\begin{equation} \label{eq:resnext}
\mathnormal{y} =  \mathnormal{x} + \sum_{i=1}^{\mathcal{C}}\mathcal{T}_\mathnormal{i}(\mathnormal{x}) 
\end{equation}
where $\mathcal{C}$ is the cardinality and $\mathcal{T}_\mathnormal{i}$ is the basis function.

We have restricted the cardinality to 8, instead of 32 used in ResNeXt as we have fewer channels to distribute into parallel branches.

\subsubsection{Proposed E-NeuroNet Architecture} 
\label{subsec:method_rla_oa}
The proposed E-NeuroNet has 80 layer encoder-decoder architecture which uses the fully 3D convolutional residual multi-branch module described by the Eq. \ref{eq:resnext} as the building block. We have utilized the convolutional layers for the encoder and Deconvolution layers (also known as convolutional transpose layers) for the decoder. For downsampling and upsampling, a stride of 2 has been utilized. Fig. \ref{fig:architecture} shows the overview of our architecture. Initial experiments (mentioned in supplementary material) involved optimization of the network hyper-parameters and aspects related to the architecture, and final chosen configuration of the E-NeuroNet is as follows:
\begin{itemize}
	\item 80 layer encoder-decoder architecture
	\item Fully convolution encoder, stride 2 for downsampling 
	\item Fully deconvolution decoder, stride 2 for upsampling
	\item Cardinality of 8 
	\item Layer Dropout of 0.8
	\item No batch normalization
	\item LeakyReLU activation with rate of 0.3
\end{itemize}

A deconvolution operation \cite{noh2015deconvnet},  converts activation at a single voxel into multiple voxel activations. This  leads to  dense up-sampled output, in comparison to  convolution which leads to sparse up-sampled output. 
This observation was also empirically supported by our experiments, where we show that deconvolution upsampling has a higher dice score.
Setting cardinality equal to 8 significantly decreased the network trainable parameters without compromising the performance. Setting dropout of 0.8 and kernel weight regularization of $10^{-3}$ ensured that the network generalizes for the unseen data. 
We have chosen CNN kernel size of $3 \times 3 \times 3$ and have applied LeakyReLU activation with a rate of 0.3 after each CNN layer followed by a Dropout layer.

The E-NeuroNet also utilizes long-range skip connection to add syntactic level information to semantic level information in the deeper layers of the network. Here, the coarse level features are added to the fine level features instead of their concatenation. Using multiple parallel-paths leads to computation efficiency because of decrease in CNN parameters in a layer and memory efficiency because of usage of fewer layers and fewer CNN filters in a layer. Using additive skip connections instead of concatenated ones further makes our architecture efficient without compromising accuracy.

The proposed E-NeuroNet's performance has been evaluated on FreeSurfer \cite{freesurfer2} brain extracted, bias field normalized, affine transformed, and 1 mm isotropic resampled, `norm.mgz' image file. 
This file can be extracted using `autorecon1' in FreeSurfer. These were further cropped (removing the background voxels) to resize the original 3D image from $256 \times 256 \times 256 $ to  $160 \times 192 \times 224$. Cropping images reduces the image volume by 40$\%$ and hence saves almost 60$\%$ of GPU memory.

\subsection{Segmentation Model}
\label{sec:method_lbs_sm}

\begin{figure*}[!htbp]
	\includegraphics[width=0.85\linewidth]{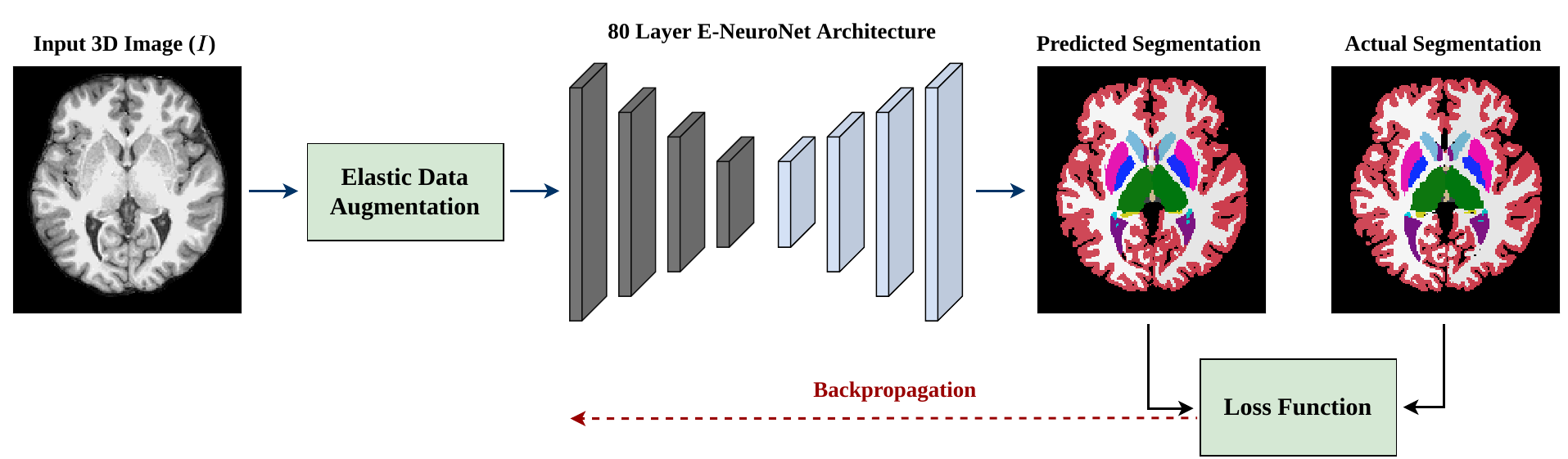}	
	\caption{Overview of our methodology: We parameterize the segmentation label probability maps using the E-NeuroNet architecture (shown in Fig. \ref{fig:architecture}) and use random elastic deformation data augmentation technique to incorporate variance into the model. This method generates synthetic deformations in training dataset, which are correlated to original images, and thus provides limited variance in terms of data augmentation.}
	\label{fig:eneuronet1}
\end{figure*}
\begin{figure*}[!htbp]
	\centering 
	\includegraphics[width=0.9\linewidth]{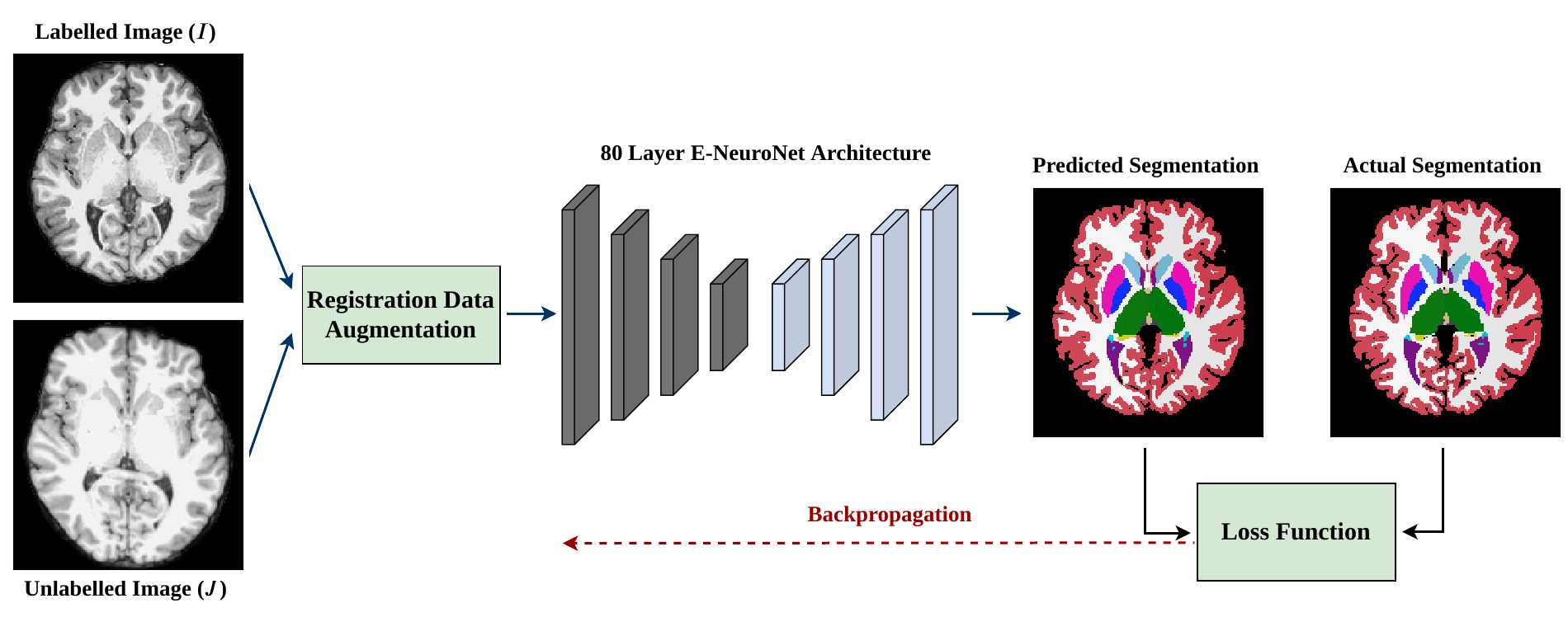}	
	\caption{Overview of our methodology in annotation efficient setting. This leverages the use of unannotated dataset while training E-NeuroNet with smaller high quality labelled dataset. Unannotated dataset was utilized for the novel registration-based data augmentation, where we randomly register a labelled image to an image in unlabelled dataset for producing uncorrelated natural deformations in the labeled dataset.}	\label{fig:eneuronet2}
\end{figure*}

The 3D image $I$ is a single channel image, as we are dealing with uni-modal input (T1-weighted input images). We also assume that $I$ has already been brain extracted and bias fields normalized. We use FreeSurfer \cite{freesurfer2} for generating the normalized and affine transformed images.

The elastic deformation data augmentation technique is utilized to incorporate variance in our model. We generate random deformation on the grid of size $3 \times 3 \times 3$ using a gaussian distribution with mean zero and standard deviation of 10 voxels. We then use B-spline interpolation to generate the smooth elastic deformations on the grid of size of the input image, using which we deform the image and the corresponding segmentation. This is similar to U-Net and V-Net data augmentation and simulates synthetic deformations in tissues in medical images and helps the network generalize better.

We parameterize the segmentation label probability maps using the architecture discussed in Sec. \ref{sec:method_rla}. We use softmax activation in the last layer to convert the output into probabilities. There are $n+1$ output channels in the segmentation architecture, where $n$ are the number of segmentation labels. Each channel represents the segmentation probabilities of voxels for a particular label and one extra channel represents the segmentation probability of the background. Let $\mathcal{C} = \{C^1,...,C^{n+1} \}$ be the channel space, $p \in \Omega$ and $l \in  \mathcal{K} $  then $C^l \in \mathcal{C}$ can be written as follows:
$$  C^l(p) = Prob(\hat{S}(p) = l )$$
We then utilize argmax over these probabilities to generate the required segmentation. The overall methodology is shown in Fig. \ref{fig:eneuronet1}.

\subsection{Annotation Efficient Learning}
\label{sec:method_lbs_ael}
The data augmentation technique discussed in  the above section (Sec. \ref{sec:method_lbs_sm}) generates synthetic deformations in the images, which are highly correlated with original image, and can
provide only limited variation to the model. 

We propose a novel registration-based data augmentation technique to produce uncorrelated natural deformations in the dataset, thereby providing enough variation to the model to generalize better. 
We also leverage the large amount of information available in unannotated datasets, which cannot be used directly in deep-learning segmentation architectures due to the unavailability of labels. 
Here we use two datasets for training, a high quality labelled dataset with limited images, and an unlabelled dataset having high variability in images. We use the unsupervised trained Deformation Field Network (DFNet) \cite{dfnet} to randomly register labelled dataset image to an image in the unlabelled dataset to generate the deformation flow field. We then utilize the flow field to deform the labelled training image, instead of using synthetic deformations. This provides non-correlated variation to our CNN model during training and leads to improved performance on unseen datasets.
Figure \ref{fig:eneuronet2} shows the overview of annotation efficient learning. 

\subsection{Loss Function}
\label{sec:method_lbs_lf}
We evaluated our model with two loss functions, the weighted cross entropy (WCE) loss and the dice loss, shown in Eq. \ref{eq:optim_seg} for training the E-NeuroNet. 
The cross entropy (CE) penalizes the uncertainty of the model in segmenting the labels, whereas the weighted cross entropy (WCE) penalizes the uncertainty weighted by the importance of labels and voxel locations. The WCE between the ground truth segmentation $S$ and the segmentation predicted by the model $\hat{S}$ can be written as: 
\begin{equation}\label{eq:wce}
\mathcal{WCE}(S,\hat{S}(\theta)) = -
\sum_{\mathnormal{l}\in \mathcal{K}}
\sum_{\mathnormal{p}\in \Omega}  \omega(p)  S_l(\mathnormal{p})  \log(P(\hat{S}(p) = l \mid \theta))
\end{equation}
where,  $\omega(p)$ is the weight corresponding to the voxel $p$, $S_l \in \{1, 0 \}$ is the ground truth segmentation for label $l$.

The uncertainty was weighted to address the problem of class imbalance and incorrect segmentation at anatomical boundaries. To address the class imbalance problem, the median frequency balancing \cite{badrinarayanan2015segnet,roy2019quicknat} was utilized, so that less frequent classes are given more weight. To address the problem of incorrect segmentation at boundaries, we give more weight to boundary locations, so that the uncertainty at boundaries gets penalized more. One can write, $\omega(p) = \omega_c(p) + \omega_b(p)$, where $\omega_c(p)$ is the class weight and $\omega_b(p)$ is the boundary weight corresponding to voxel $p$. $\omega_c$ and $\omega_b$ can be calculated using the Eqs. \ref{eq:w_c} and \ref{eq:w_b} as given below, where $\mathbb{I}$ is the Indicator function, $f_{med}$ is the median frequency, $f_{min}$ is the minimum frequency and $f_l$ is the frequency of label $l$.
\begin{equation}\label{eq:w_c}
\omega_c(p) = 
\sum_{\mathnormal{l}\in \mathcal{K}} \;
\frac{f_{med}}{f_l} \; \;
\mathbb{I}(S(p) = l)
\end{equation}
\begin{equation}\label{eq:w_b}
\omega_b(p) = 
2 \; \frac{f_{med}}{f_{min}} \; \;
\mathbb{I}( \mid \nabla S(p) > 0 \mid )
\end{equation}

The dice loss was based on dice score \cite{milletari2016vnet} that  penalizes the dissimilarity between $S$ and $\hat{S}$. The Dice loss normalizes the dissimilarity for each class, and therefore penalises each class equally, irrespective of frequency of the class. Hence weighing of classes is not required. The Dice loss for a $n$ class segmentation can be written as
\begin{multline}\label{eq:dl}
\mathcal{D}(S,\hat{S}(\theta)) = \\ -
\sum_{\mathnormal{l}\in \mathcal{K}}
\left[
\frac
{ 2 \; \sum_{\mathnormal{p}\in \Omega} S_l(\mathnormal{p}) \; P(\hat{S}(p) = l \mid \theta)}
{ \sum_{\mathnormal{p}\in \Omega} (S_l(\mathnormal{p}))^2 \; + \; \sum_{\mathnormal{p}\in \Omega} (P(\hat{S}(p) = l \mid \theta))^2} \right]
\end{multline}
The second term $\mathcal{R}$ in Eq. \ref{eq:optim_seg} determines regularization of the network parameters, aimed at avoiding the overfitting to the training data. We regularize the problem with L-2 norm of network parameters, $
\mathcal{R}(\theta) = \sum_{\mathnormal{\theta}\in \Theta} \; \theta^2 $.
\subsection{Implementation}
\label{sec:method_lbs_ti}
We utilized Nvidia Quadro RTX 8000 48GB GDDR6 PCIe 3.0 GPU and Intel 10 Core i9 9900X CPU for all computations carried out in this work. All learning methods were implemented using Tensorflow \cite{tensorflow} and Keras \cite{chollet2015keras} frameworks. We trained our networks using ADAM Optimizer \cite{adam} with the learning rate of $10^{-3}$. We reduced the weight by an order of 10, after every 100 epochs.
To avoid any possibility of gradient explosion, we have clipped the gradient beyond the norm of 1. We have trained E-NeuroNet for 300 epochs using the batch size of 1. Our implementation is available as open-source at: \url{https://github.com/oberoigaurav/eneuronet}.

\section{Experimental Setup}
\label{sec:es}

\subsection{Datasets}
\label{sec:es_du}

\begin{figure}[!htbp]
	\centering
	\includegraphics[width=0.9\linewidth]{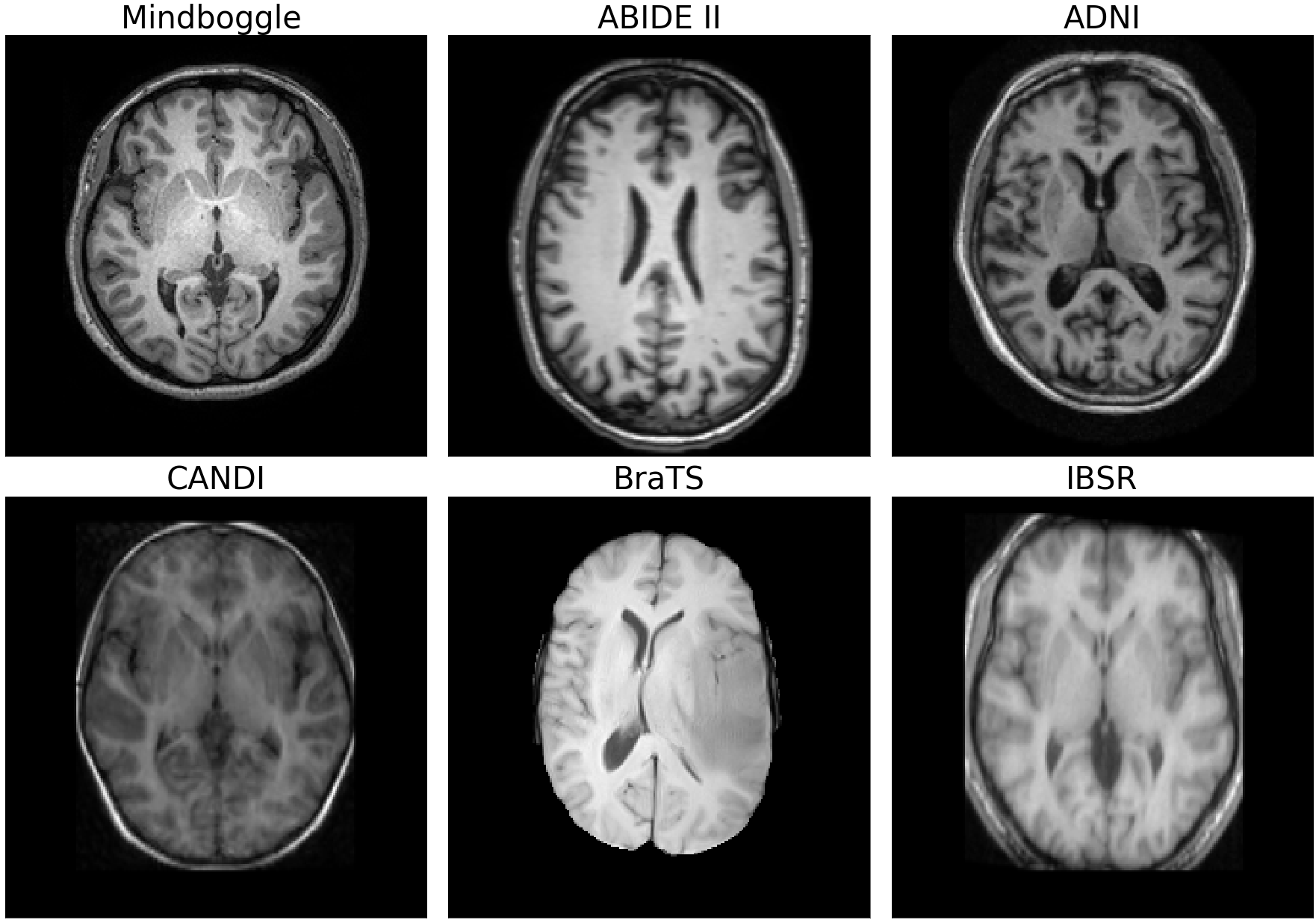}
	\caption{Axial View of Example T1-Weighted MR Images taken from different datasets used in the work. Mindboggle-101, ABIDE II and ADNI datasets show good contrast between different brain structures, therefore we use Mindboggle's subset for training and ABIDE II \& ADNI for evaluating the generalization performance. We use CANDI dataset which has the sample age distribution between 4-17 years to evaluate the effect of age distribution on model's performance. IBSR dataset has lower contrast and resolution as compared to Mindboggle and therefore we used it to check the sensitivity of our model against noisy data. We  use BraTS dataset to test the robustness of our model against deformation in the brain structures.}
	\label{fig:alldatasets}
\end{figure}

\subsubsection{Mindboggle-101}
\label{sec:es_du_mb}

Publicly available Mindboggle-101 \cite{mindboggle} dataset was utilized for training and evaluating the performance of the E-NeuroNet. Mindboggle is a collection of 101 T1-weighted human brain MR Images, available along with FreeSurfer \cite{freesurfer2} structural segmentation, FreeSurfer cortical parcellation and manually edited cortical parcellation. 
It is one of the largest and most complete set of publicly accessible dataset specifically developed for assessing performance of segmentation methods.

Mindboggle-101 comprises many sub-datasets: NKI-RS-22, NKI-RS-20, MMRR-21, MMRR-3T7T-2, HLN-12, OASIS-TRT-20 and Colin27-1, Twins-2, and Afterthought-1. More details about Mindboggle-101 dataset can be found at \url{https://mindboggle.info/data.html}.

As discussed earlier, we have utilized FreeSurfer v6.0 processed T1-weighted images as input and FreeSurfer v6.0 generated structural segmentation for training and evaluation of the proposed E-NeuroNet. 

\subsubsection{ABIDE II}
\label{sec:es_du_abide}

The Autism Brain Imaging Data Exchange II (ABIDE II) \cite{di2017enhancing} initiative was started in 2016 with an aim of facilitating discovery science on the autism spectrum disorders (ASD), which are recognized to occur in more than 1\% of the children. The dataset was developed to understand the neural basis of autism and contains 1114 MRI scans with the age range of 5-64 years. Of 1114, 
ASD subjects were 521 and rest 593 were controls. All scans were acquired using 3 Tesla scanners. ABIDE II is available at \url{http://fcon_1000.projects.nitrc.org/indi/abide/abide_II.html}. We have used 30 random samples from ABIDE II to test the generalization performance of our model. 

\subsubsection{ADNI}

The Alzheimer Disease Neuroimaging Initiative (ADNI) was started in 2003 for developing clinical, medical, genetic, and biochemical biomarkers for the detecting Alzheimer Disease (AD). The dataset contains more than 2000 MRI scans of subjects with AD, mild cognitive disorder and controls, acquired using 1.5T and 3T-MRI scanners. ADNI is available at \url{http://adni.loni.usc.edu}. We have used 20 random samples consisting of 10 1.5T and 10 3T scans from the ADNI to test the generalization performance of our model. 

\subsubsection{CANDI}

The Child and Adolescent Neurodevelopment Initiative (CANDI) \cite{kennedy2012candishare} was started in 2012 for the development of intervention and prevention strategies for psychiatric disorders in children. It consists of 103 T1-weighted images, along with anatomical segmentation, with the age range of 4-17 years. The dataset consists of 29 healthy controls, 20 subjects with schizophrenia spectrum, 19 subjects with Bipolar Disorder with Psychosis, and 35 subjects with bipolar disorder without psychosis. CANDI is available at \url{https://www.nitrc.org/projects/candi_share/}. We have used 20 random samples from CANDI to test the effect of change in distribution in the dataset on the model's performance.

\subsubsection{IBSR}

The  Internet Brain Segmentation Repository
 (IBSR) \cite{ibsr} was originally supported by the NIH from the National Institute of Neurological Disorders and Stroke (NINDS) and aided research in MR brain segmentation by researchers at Boston University, Draper Laboratory, Northeastern University, Massachusetts Institute of Technology, and Massachusetts General Hospital / Harvard Medical School. The dataset is provided by the Center for Morphometric Analysis at Massachusetts General
Hospital and is freely available at \url{http://www.cma.mgh.harvard.edu/ibsr/}, \url{https://www.nitrc.org/projects/ibsr/}.

IBSR consists of 18 T1-weighted MR Images (1.5mm slice thickness) along with expert-labelled segmentation into 43 structures. The dataset has lower contrast and resolution as compared to Mindboggle and other datasets which makes it challenging to segment the images into individual structures. We used this dataset, to test the robustness of our model against noisy data with lower resolution and lesser information. We also used this dataset to compare the performance of our method against manual expert-labelled segmentation.

\subsubsection{BraTS}

Multimodal Brain Tumor Segmentation (BraTS) \cite{brats}, \cite{brats2017}, \cite{brats2018} Challenge 2020 Data is a collection of ample multi-institutional routine clinically-acquired pre-operative multimodal MRI scans of glioblastoma (GBM/HGG) and lower grade glioma (LGG), with pathologically confirmed diagnosis. The dataset consists of native T1, post-contrast T1-weighted, T2-weighted and T2 Fluid Attenuated Inversion Recovery volumes, and was acquired with different clinical protocols and various scanners from multiple institutions. The provided data is distributed after their pre-processing, i.e. co-registered to the same anatomical template, interpolated to the same resolution (1 mm) and skull-stripped.

All images have been segmented manually, by one to four raters, following the same annotation protocol, and their annotations were approved by experienced neuro-radiologists. Annotations comprise the GD-enhancing tumor, the peritumoral edema, and the necrotic and non-enhancing tumor core, as described both in \cite{brats}. We used 30 random samples from BraTS to test the robustness of our model against deformation in the brain due to conditions like Tumor or external damage. The dataset is freely available at \url{https://www.med.upenn.edu/cbica/brats2020/}.

\subsection{Evaluation Metrices}
\subsubsection{Dice Score}
\label{sec:es_em}
 We utilized the mean dice overlap between the ground truth segmentation $S$ and segmentation estimated by E-NeuroNet or other methods $\hat{S}$ to evaluate the performance of respective segmentation methods. Dice overlap for a label $l$ between $S$ and $\hat{S}$, is given by, 
\begin{equation}
Dice(S_l, \hat{S}_l(\theta) )= 2\; . \; \frac{|\mathnormal{S_l}
	\; \cap \; \mathnormal{\hat{S}_l(\theta)}|}
{|\mathnormal{S_l}|
	+ 
	\; |\mathnormal{\hat{S}_l(\theta)}|}
\end{equation}
where, $\mathnormal{l} \in \mathcal{K}$ and $\mathcal{K}$ is the label space. We computed the mean dice overlap between all the labels of segmented $S$ and $\hat{S}$ using,
\begin{equation}
Mean \; Dice(S, \hat{S}(\theta))= \frac{1}{|\mathcal{K}|}  \sum_{ l \in \mathcal{K} }
Dice(S_l, \hat{S}_l(\theta))
\end{equation}
We used the 30 anatomical structures (occupying at least 100 voxels per structure) for calculating the dice overlap. {These 30 structures are shown in Fig. 2 of the supplementary material.}  

\subsubsection{Average Hausdorff Distance}

The average Hausdorff Distance (Avg HD) is a metric used to measure the performance of two point sets. It can also be used  for the comparison of ground truth segmentation with predicted segmentation by considering them as point sets, where a lower value of Avg HD signifies better performance of the segmentation method. The advantage of Avg HD over Dice Score is that it takes voxel localization into account. Also, the advantage of  Avg HD over HD is that HD quantifies only the largest segmentation error, whereas Avg HD takes all distances of point pairs between two segmentation images into account.


Let $S_l$ and $\hat{S}_l$ be the binary label maps of ground truth and predicted segmentation respectively for a label $l$, then Avg HD for label $l$ is given by,

\begin{multline}
Avg \, HD(S_l, \hat{S}_l(\theta) )= \\
\frac{1}{2|S_l|}\;
\sum_{ i \in {S_l} } \min_{j \in \hat{S}_l} d(i,j)
+
\frac{1}{2|\hat{S}_l|}\;
\sum_{ j \in \hat{S_l} } \min_{i \in S_l} d(i,j)
\end{multline}

We take the mean of Avg HD over each of the 30 subcortical structures, to find the Mean Avg HD as follows,

\begin{equation}
Mean \, Avg \, HD(S, \hat{S}(\theta))= \frac{1}{|\mathcal{K}|}  \sum_{ l \in \mathcal{K} }
Avg \, HD(S_l,\hat{S_l}(\theta))
\end{equation}

\subsubsection{Global Consistency Error}
Global consistency error (GCE) is the measure of consistency between a pair of segmentations. If the subsets of regions in predicted segmentation is consistently merging into some region in the ground truth segmentation, then the consistency error between the ground truth and predicted  segmentation is low. 

The measure of error between ground truth segmentation $S_l$ and predicted segmentation $\hat{S_l}$ for a label $l$, at a voxel location $p$ is defined as

\begin{equation}
E(S_l, \hat{S}_l(\theta), p) = 
\frac{|R(S_l, p) \setminus R(\hat{S}_l(\theta), p)|}{|R(S_l, p) |}
\end{equation}

where $R(S_l, p)$ is the region of ground truth segmentation that contains pixel p, 
$ \setminus $ is the difference between to sets and $|\,.\,|$ is the set cardinality. The measure of error is not symmetric and therefore we take the $\min$ of errors along the two directions.

GCE between ground truth segmentation $S_l$ and predicted segmentation $\hat{S_l}$ for a label $l$ is taken as the average of the minimum of the two directed errors for all voxels, as shown below,

\begin{multline}
GCE (S_l, \hat{S}_l(\theta) )= \\
\frac{1}{|\Omega|} \min
\left(  
\sum_{ p \in {\Omega} }  E(S_l, \hat{S}_l(\theta), p)
\; , \;
\sum_{ p \in {\Omega} } E(\hat{S}_l(\theta), S_l,p)
\right)
\end{multline}

where $\Omega$ is the segmentation voxel sample space. The mean GCE for all the labels in the ground truth and predicted segmentation is calculated as,

\begin{equation}
Mean \, GCE(S, \hat{S}(\theta))= \frac{1}{|\mathcal{K}|}  \sum_{ l \in \mathcal{K} }
GCE(S_l,\hat{S_l}(\theta))
\end{equation}

All the metrics discussed above were calculated using EvaluateSegmentation Tool \cite{TA2015} which is freely available at \url{https://github.com/Visceral-Project/EvaluateSegmentation}.

\subsection{Baseline Methods}
\label{sec:es_bm}
We utilized FastSurfer \cite{henschel2020fastsurfer} and QuickNAT \cite{roy2019quicknat}, which are 2.5D learning-based method for segmentation of neuroanatomy, as the baseline methods for comparison with the proposed E-NeuroNet. These 2.5D methods uses 2D architecture, but train three models, one along each of the axial, coronal and sagittal planes and then aggregate of segmentation results generated along these planes to produce the final output.
FastSurfer is the current state-of-the-art and segment the brain structures under 1 minute (on GPU), whereas QuickNAT segment then under 20 seconds (on GPU).
We also deployed standard 3D U-Net and V-Net architectures proposed for medical image segmentation to provide comprehensive comparison. 

For a fair comparison, we trained all baseline methods (including proposed method) on the 
Mindboggle training dataset using the hyper-parameters and settings suggested by the respective methods. 

\section{Results}
\label{sec:res}
This section compares the performance of the proposed E-NeuroNet, with the 3D U-Net($\times1/2$), V-Net, QuickNAT and FastSurfer methods, trained in their original settings (hyper-parameters, loss function, data augmentation, etc). Here, 3D U-Net($\times1/2$) utilized half the number of channels proposed for each layer, as original 3D U-Net was unable to run (Out Of Memory error) on our 48 GB GPU.

\begin{table*}[!h]
	\centering
	\caption{Comparison of Segmentation Methods. The methods are trained on Mindboggle Training set in their original settings (hyper-parameters, loss function, data augmentation). We utilized a batch size of one to train 3D methods including E-NeuroNet.  E-NeuroNet shows superior runtime performance and computation \& memory efficiency as compared to the baseline methods.}
	\begin{tabular}{l|c|c|c|c|c}
	\toprule
		\multirow{2}{*}{{Method}} &
		\multirow{2}{*}{{CNN Type}} &
		\multirow{2}{*}{{Memory (GB)}}& \multirow{2}{*}{{Parameters (M)}} &
		\multicolumn{2}{c}{ {Run Time}}\\\cline{5-6}
		& & & & {GPU sec} & {CPU sec} \\
    \midrule	
		3D U-Net($\times1/2$) & 3D & 34.1GB & 22.6M & 0.75 $\pm$ 0.01&  154.1 $\pm$ 0.2\\
		V-Net & 3D & 33.7GB & 974.2M& 1.13 $\pm$ 0.01& 292.7 $\pm$ 0.3 \\	
		QuickNAT & 2.5D &  \textbf{13.9GB}& 3.52M & 13.5 $\pm$ 0.3 & 13015 $\pm$ 218 \\
		FastSurfer & \textbf{2.5D} & 16.3GB & \textbf{1.80M} &   23.4$\pm$0.4& 29742 $\pm$ 1357 \\
		E-NeuroNet & \textbf{3D} & \textbf{17.2GB} &  \textbf{1.81M }& \textbf{0.32 $\pm$ 0.01} & \textbf{44.3 $\pm$ 0.3}\\ 
    \bottomrule
	\end{tabular}
	\label{tab:seg_comp}
\end{table*}

\subsection{Computation and Memory Efficiency}
\label{sec:res_cme}
Proposed E-NeuroNet takes about 17.2 GB of GPU memory for training and evaluation using the batch size of one, as compared to V-Net which takes 33.7 GB and 3D U-Net ($\times1/2$) which takes 34.1 GB (Original 3D U-Net would take approx 68.2 GB). The Table-\ref{tab:seg_comp} provides the detailed comparison of methods discussed in this work.  FastSurfer (16.3GB) and QuickNAT (13.9 GB) trained along one of the planes, take lesser memory than E-NeuroNet (17.2GB), but FastSurfer and QuickNAT are 2D ensemble-based methods which would require 3 such models, whereas E-NeuroNet is a fully 3D method requiring only one model. The total number of trainable parameters in E-NeuroNet are also significantly lesser than the other methods, even lesser than a 2D QuickNAT model trained along one of the planes. Our method takes less than a second on GPU and less than 45 seconds on CPU to generate the segmentation and is significantly faster when compared to FastSurfer (23.4 GPU sec, 29742 CPU sec) and QuickNAT (13.5 GPU sec, 13015 CPU sec).
On GPU, proposed E-NeuroNet is $\sim$70 times faster than FastSurfer and $\sim$40 times faster than QuickNAT, and on CPU, it is $\sim$650 times faster than FastSurfer and
$\sim$300 times faster than QuickNAT.

\begin{figure*}[!htbp]
	\centering
	\includegraphics[width=0.78\linewidth]{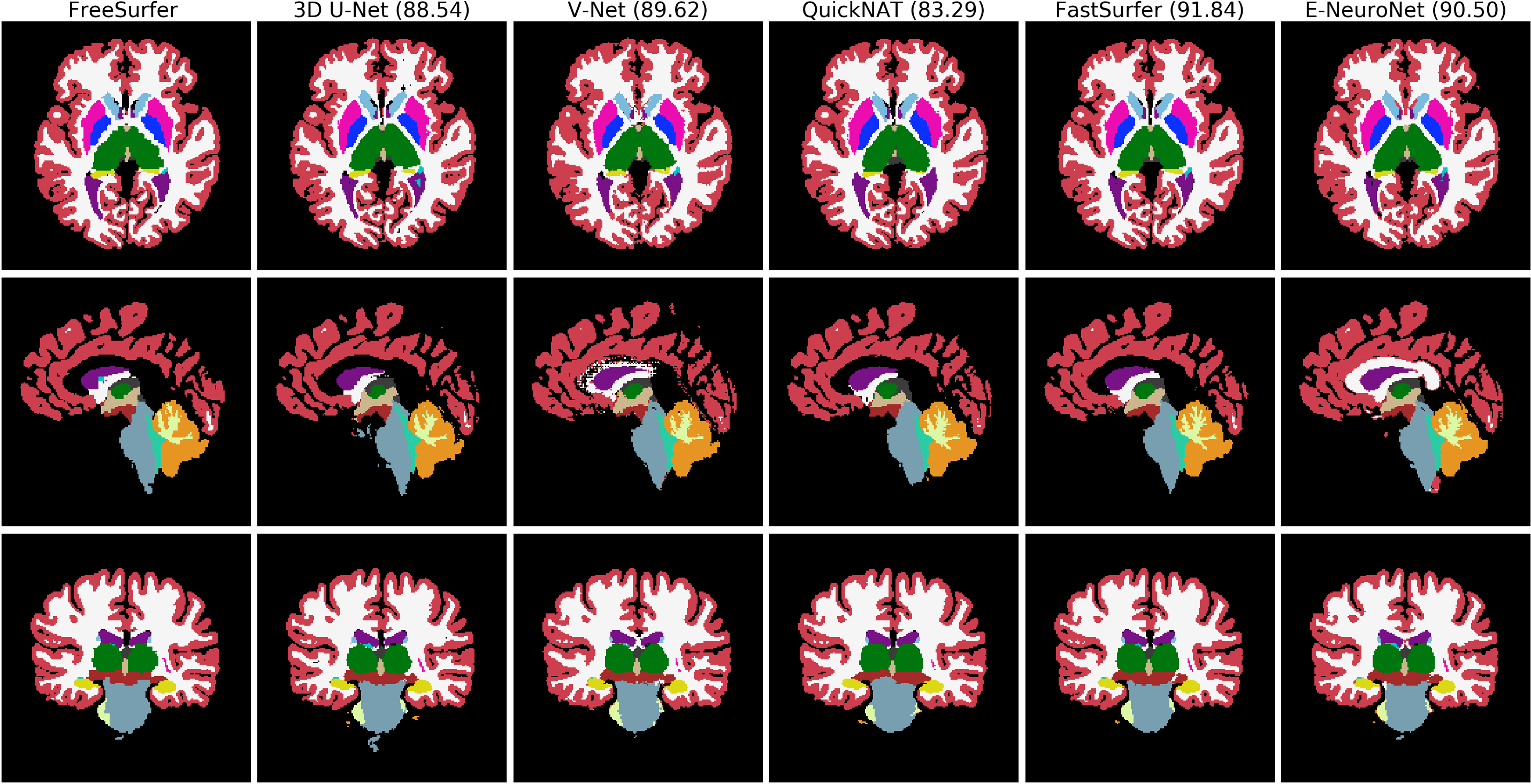}
	\includegraphics[width=0.204\linewidth]{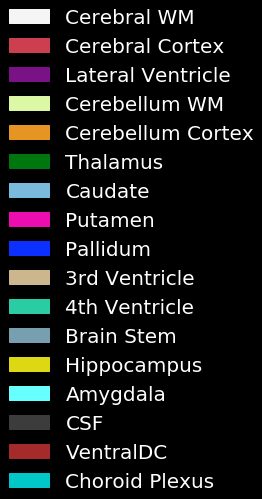}
	\caption{Axial, Coronal and Sagittal views of anatomical segmentation generated for HLN-12-11 subject (Mindboggle test set). Dice score obtained by different methods for this subject was provided in parenthesis. }
	\label{fig:segmentedvolumes}
\end{figure*}

\begin{figure}[!htbp]
	\centering
	\includegraphics[width=0.9\linewidth]{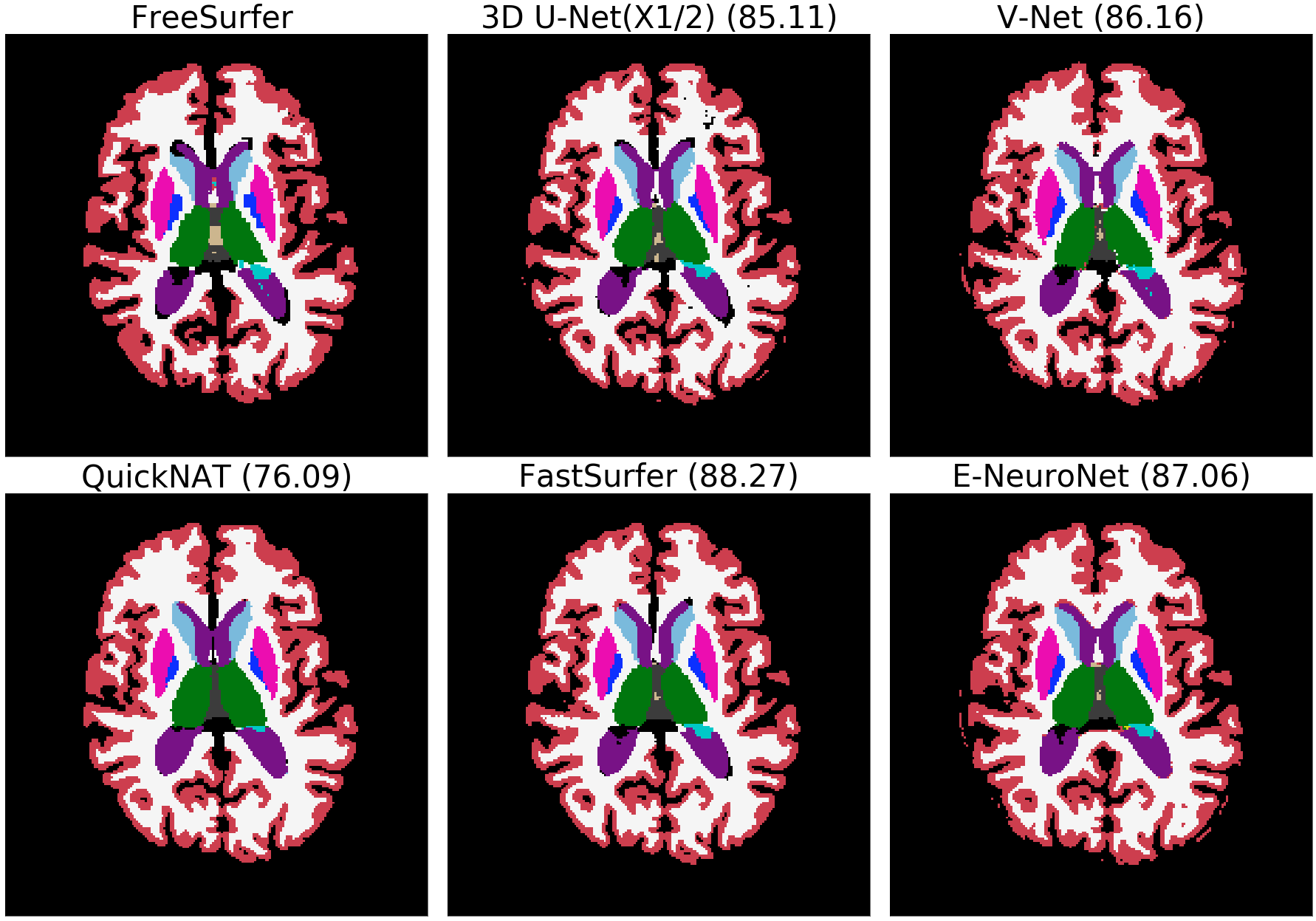}
	\caption{Generalization Performance: Axial view of segmentation generated for one example subject from ADNI dataset.}
	\label{fig:segmentedvolumes_adni}
\end{figure}

\begin{figure}[!htbp]
	\centering
	\includegraphics[width=0.9\linewidth]{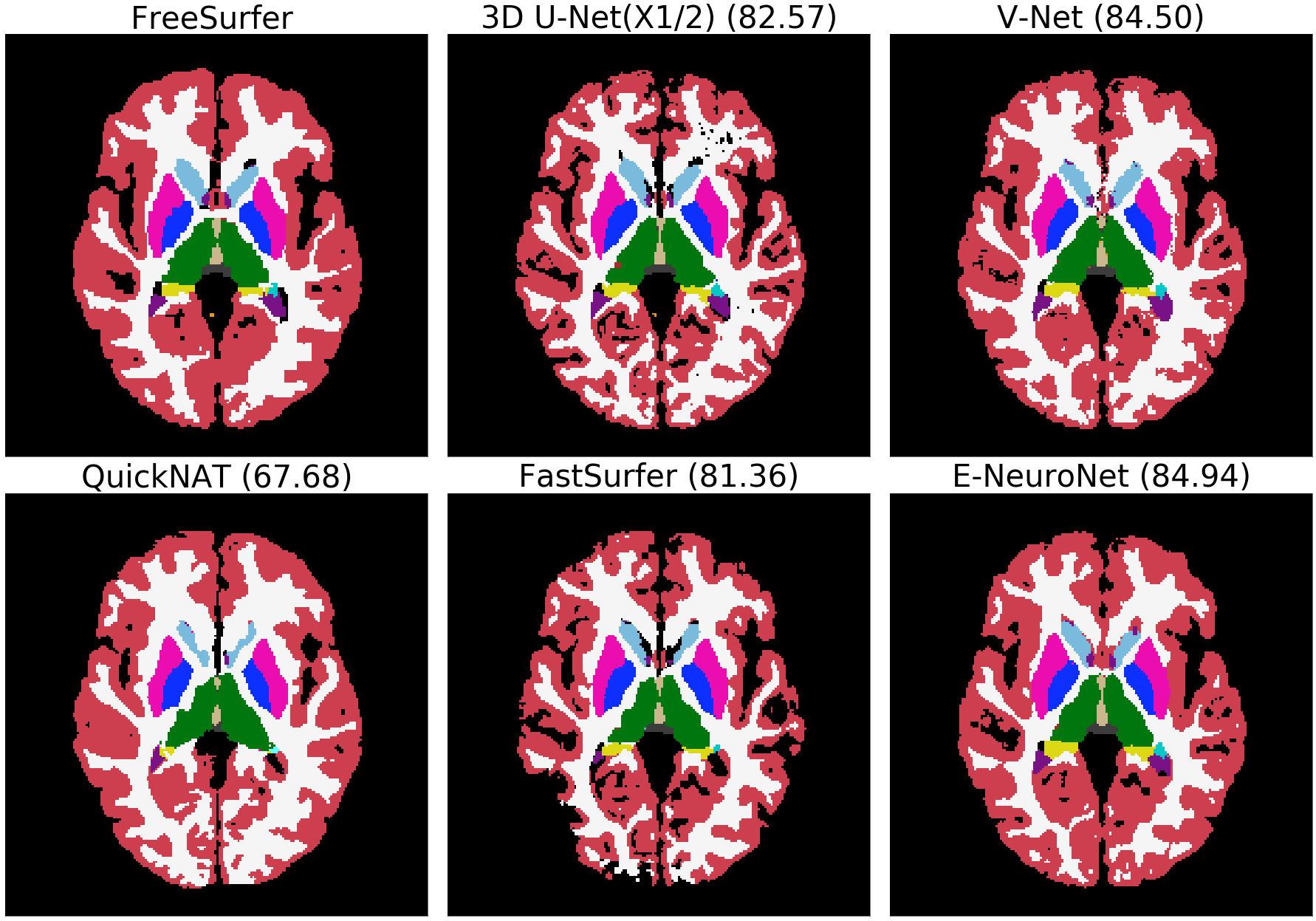}
	\caption{Sensitivity to Age Distribution: Axial view of segmentation generated for one example subject from CANDI dataset.}
	\label{fig:segmentedvolumes_candi}
\end{figure}

\begin{figure}[!htbp]
	\centering
	\includegraphics[width=0.9\linewidth]{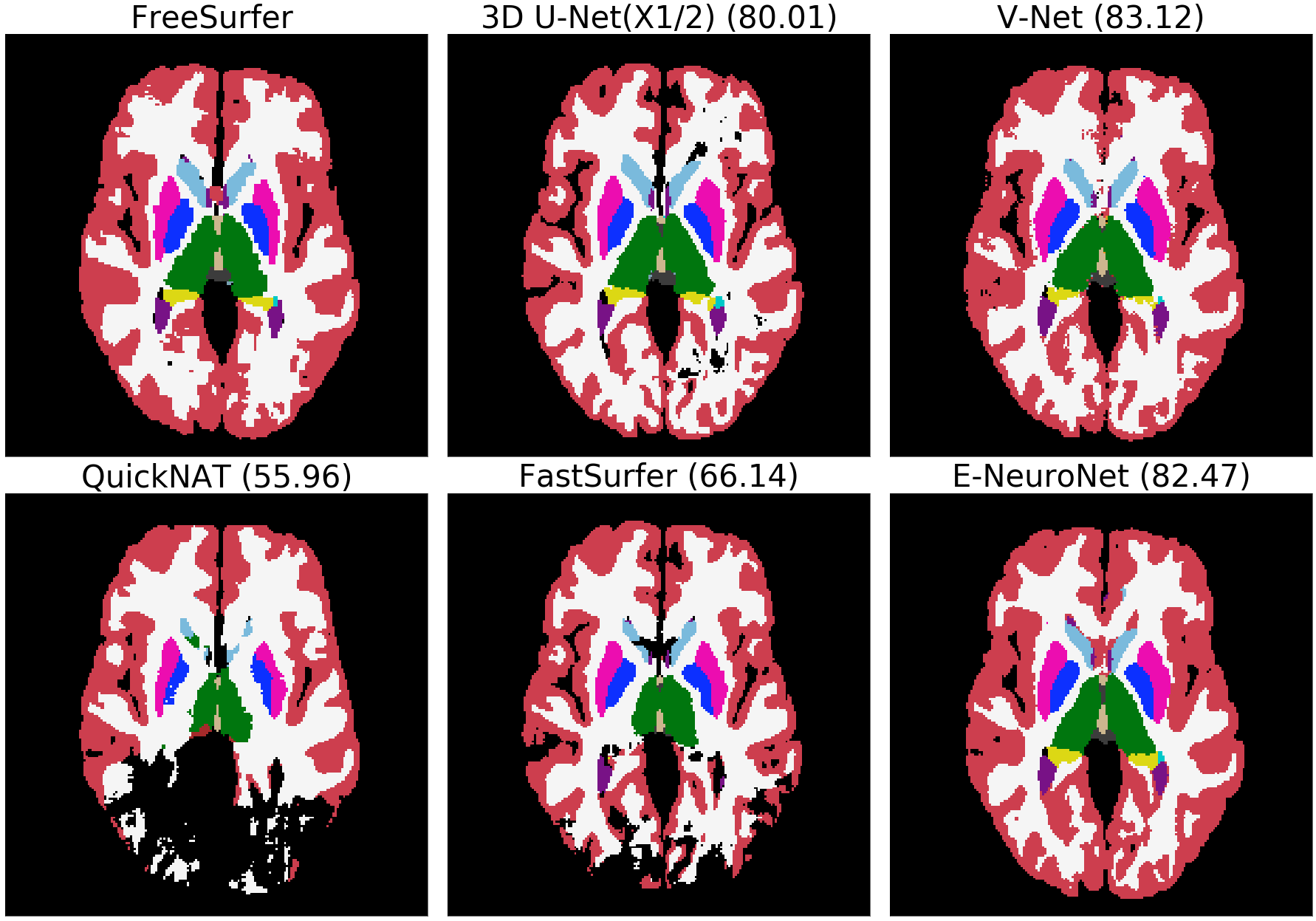}
	\caption{Sensitivity to Contrast \& Resolution: Axial view of segmentation generated for one example subject from IBSR dataset.}
	\label{fig:segmentedvolumes_ibsr}
\end{figure}

\begin{figure}[!htbp]
	\centering
	\includegraphics[width=0.9\linewidth]{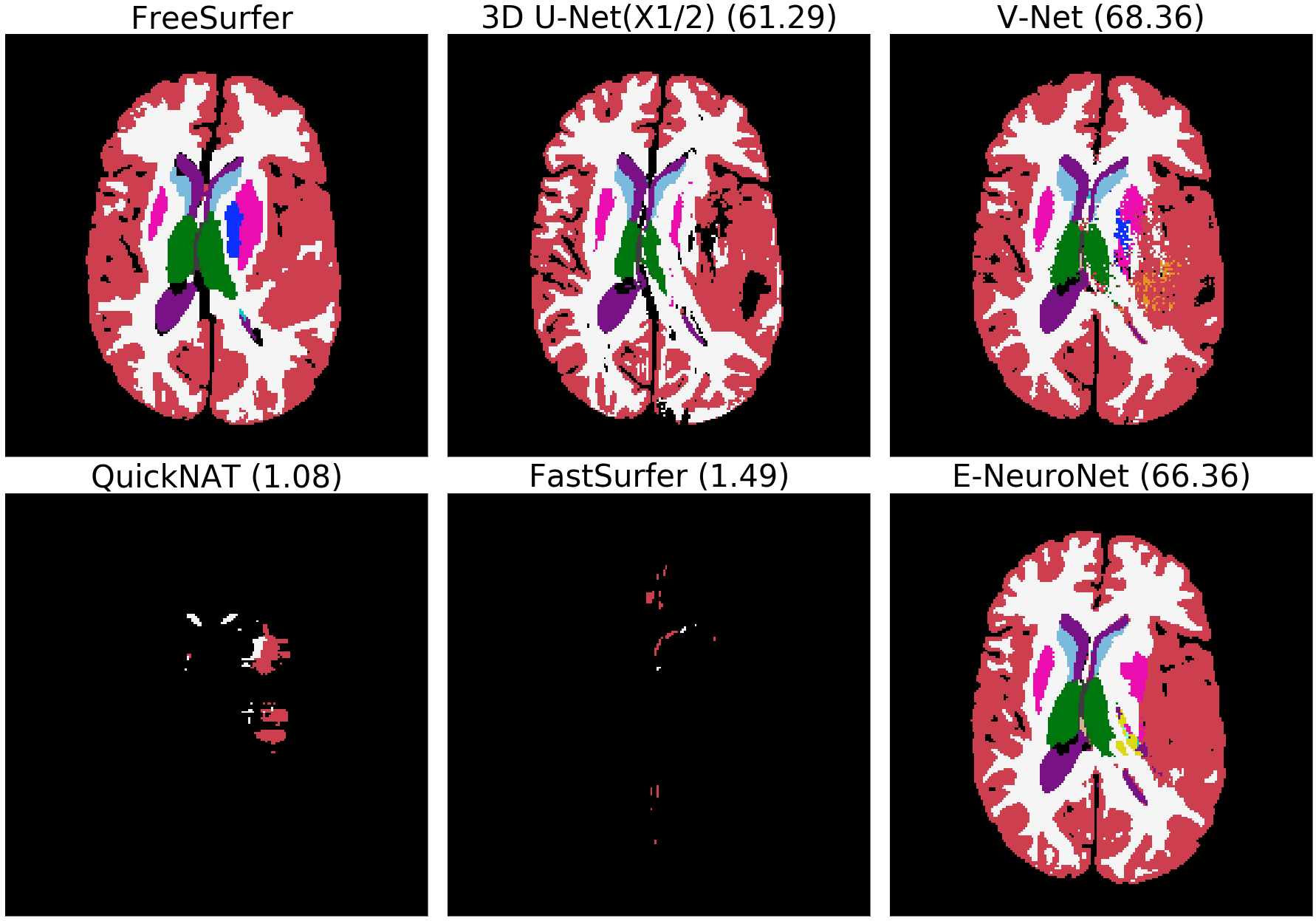}
	\caption{Robustness to Brain Deformation: Axial view of segmentation generated for one example subject from BraTS dataset.}
	\label{fig:segmentedvolumes_brats}
\end{figure}

\begin{figure*}[!htbp]
	\centering
	\includegraphics[width=0.9\linewidth]{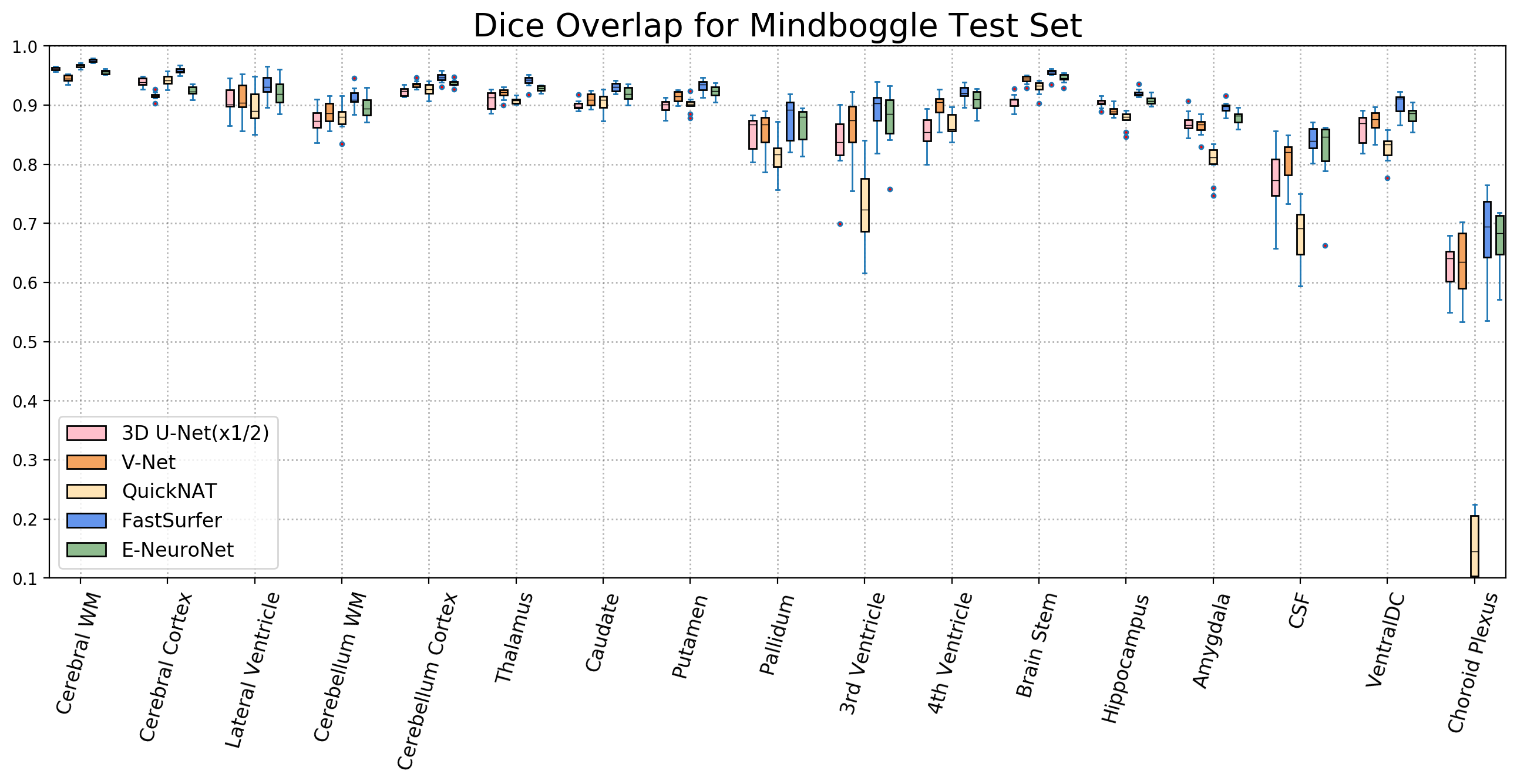}
	\caption{Boxplot for average dice overlap over Mindboggle test set for 30 anatomical structures. We averaged the left hemisphere and right hemisphere dice scores for the ease of visualization.}
	\label{fig:boxplot_lbs}
\end{figure*}

\subsection{Evaluation on Mindboggle-101 test subset}
\label{sec:res_mb}
For this experiment, we evaluate the performance of all methods on the Mindboggle test set containing 10 images for segmentation into 30 anatomical structures. Table-\ref{tab:seg_comp} shows the mean dice overlap between the FreeSurfer segmentation and the segmentation generated by the baseline methods \& the proposed method.

Our proposed method, E-NeuroNet shows dice score comparable to the current state-of-the-art methods. Mean dice overlap for E-NeuroNet is 89.24\% as compared to the FastSurfer which is 90.73\% and QuickNAT which is 82.66\%. Avg HD and GCE also shows the similar performance.

Figure \ref{fig:segmentedvolumes} visually shows the performance of all discussed methods for HLN-12-11 subject along the axial, sagittal and coronal planes. Figure \ref{fig:boxplot_lbs} shows the box-plot of dice overlap over 30 anatomical structures for Mindboggle test images. We have taken the average of dice over the left and right hemisphere for the ease of understanding.

\begin{table}[!h]
	\centering
	\caption{Comparison of segmentation methods on test subset of Mindboggle-101 dataset.}
	\begin{tabular}{l|c|c|c}
	\toprule
		Method &
		Dice (\%) &HD (mm) & GCE \\
		\midrule
		3D U-Net($\times1/2$) & 87.35 &  0.163 & $1.28 \times 10^{-3}$ \\ 
		V-Net  & 88.07 & 0.156 & $1.56 \times 10^{-3}$  \\ 
		QuickNAT & 82.66 & 0.409 & $1.22 \times 10^{-3}$   \\	
		FastSurfer & \textbf{90.73} & 0.114 & $0.86 \times 10^{-3}$ \\
		E-NeuroNet & \textbf{89.24} & 0.143 & $1.39 \times 10^{-3}$ \\
		\bottomrule
	\end{tabular}
	\label{tab:abide}
\end{table}

\begin{figure*}[!htbp]
	\centering
	\includegraphics[width=0.9\linewidth]{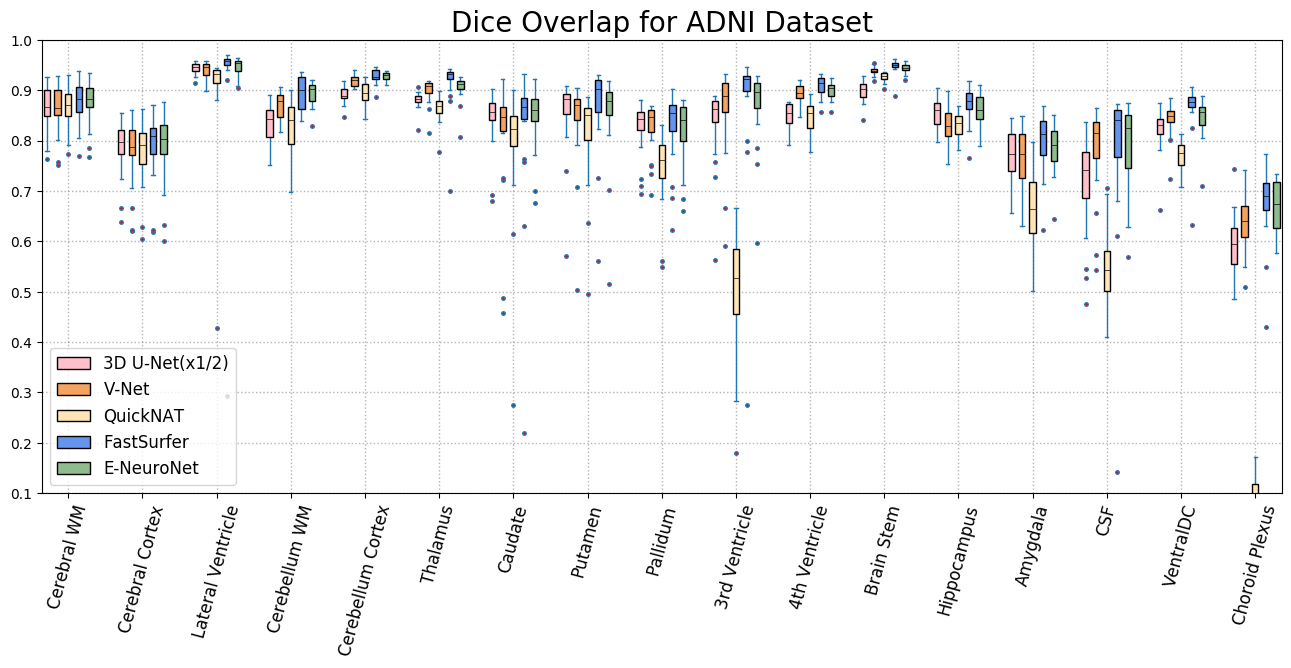}
	\caption{Generalization Analysis: Boxplot for average dice overlap over ADNI data subset for 30 anatomical structures. We averaged the left hemisphere and right hemisphere dice scores for the ease of visualization.}
	\label{fig:boxplot_adni}
\end{figure*}

\subsection{Generalization Performance}
\label{sec:res_gp}
\begin{table}[!h]
	\centering
	\caption{Comparison of segmentation methods on ABIDE II data subset.}
	\begin{tabular}{l|c|c|c}
	\toprule
		Method &
		Dice (\%) &HD (mm) & GCE \\
		\midrule
		3D U-Net($\times1/2$) & 83.62 & 0.553 & $3.18 \times 10^{-3}$\\ 
		V-Net & 85.92 & 0.560 & $2.82 \times 10^{-3}$ \\ 
		QuickNAT & 76.93 & 0.452 & $3.11 \times 10^{-3}$\\	
		FastSurfer & \textbf{87.62} & 0.170 & $2.47 \times 10^{-3}$ \\
		E-NeuroNet & \textbf{87.11} & 0.232 & $2.65 \times 10^{-3}$  \\
		\bottomrule
	\end{tabular}
	\label{tab:abide}
\end{table}

\begin{table}[!h]
	\centering
	\caption{Comparison of segmentation methods on ADNI data subset.}
	\begin{tabular}{l|c|c|c}
	\toprule
		Method &
		Dice (\%) &HD (mm) & GCE \\
	\midrule
		3D U-Net($\times1/2$) & 82.72 & 0.281 & $2.92 \times 10^{-3}$ \\ 
		V-Net & 83.61 & 0.258 & $2.95  \times 10^{-3}$\\ 
		QuickNAT & 74.64 & 0.663 & $3.07 \times 10^{-3}$ \\	
		FastSurfer & \textbf{85.12} & 0.256 & $2.68 \times 10^{-3}$ \\
		E-NeuroNet & \textbf{85.04} & 0.239 & $2.75 \times 10^{-3}$ \\
	\bottomrule
	\end{tabular}
	\label{tab:adni}
\end{table}
\subsubsection{Comparison on ABIDE II and ADNI}
\label{sec:res_abide}
To test the generalization performance of our method and the baseline methods, we utilized  30 T1-weighted images of ABIDE II and 20 T1-weighted images of ADNI datasets. As discussed earlier, we use ABIDE and ADNI for this experiment because there is a good contrast between brain structures in these datasets as shown in Fig. \ref{fig:alldatasets}. This represents the typical clinical scenario, where the test population is unseen but usually similar to training samples. 

Tables-\ref{tab:abide} and \ref{tab:adni} show that E-NeuroNet and FastSurfer have comparable generalization performance on unseen datasets. We can also observe that the gap between FastSurfer and E-NeuroNet has reduced from $1.5\%$ in Mindboggle to $0.08\%$ in ADNI which can be attributed to the utilization of higher regularization of kernel weights ($10^{-3}$) and more dropout of layers (80\%) as compared to  other methods. Fig. \ref{fig:boxplot_adni} shows the boxplot for ADNI dataset for more insights into dice overlap of individual structures. {Boxplot for ABIDE II dataset can be found in supplementary material.}


\begin{figure*}[!htbp]
	\centering
	\includegraphics[width=0.9\linewidth]{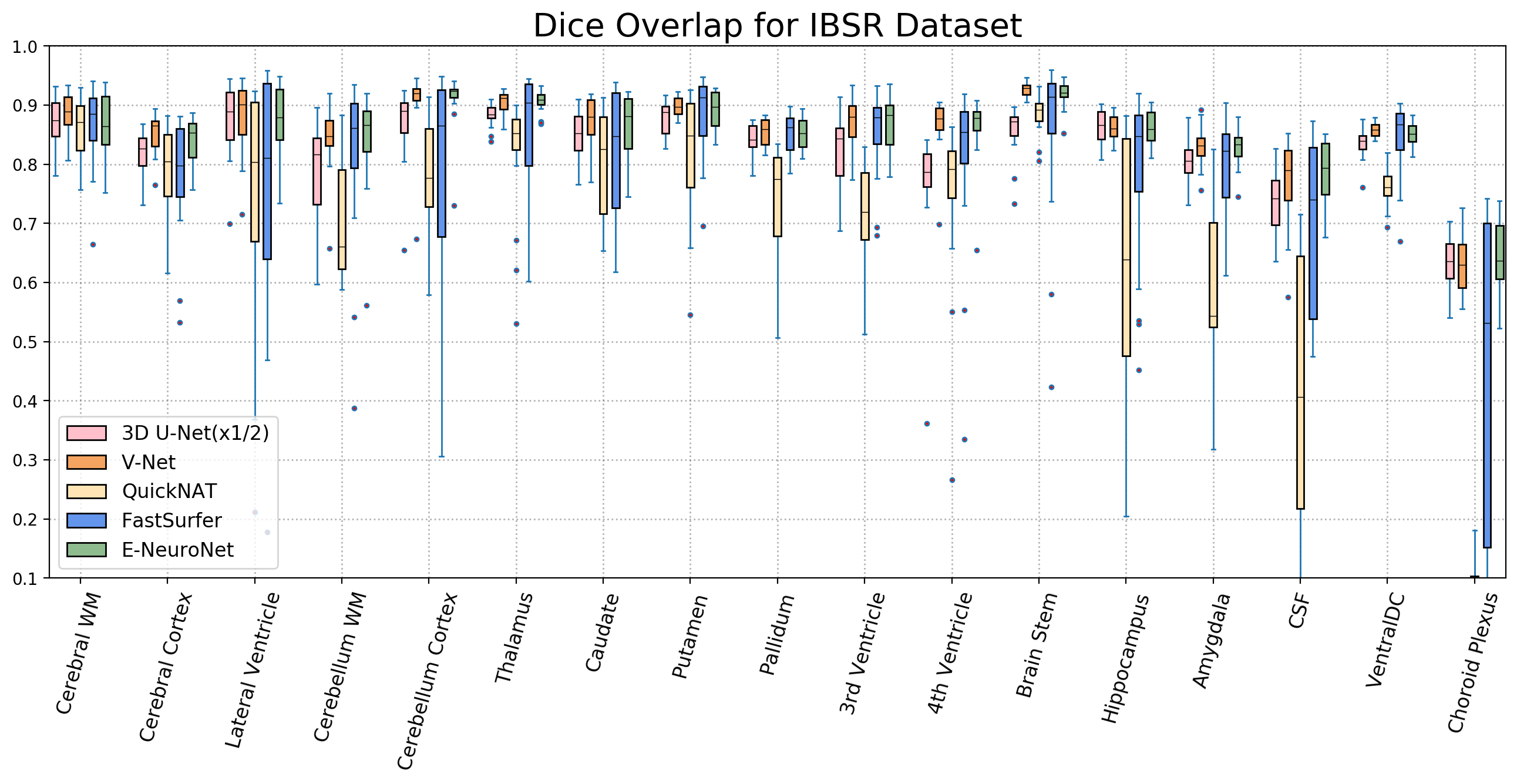}
	\caption{Sensitivity Analysis: Boxplot for average dice overlap over IBSR data subset for 30 anatomical structures. We averaged the left hemisphere and right hemisphere dice scores for the ease of visualization.}
	\label{fig:boxplot_ibsr}
\end{figure*}

\subsection{Sensitivity Analysis}
\label{sec:res_sa}
Here we test the change in performance of the baseline methods and the proposed E-NeuroNet for changes in input image age distribution, gradient information available in the image and deformation in the brain structures. This analysis helps us identify how robust are different methods in a clinical setting. 

\begin{table}[!h]
	\centering
	\caption{Comparison of segmentation methods on CANDI data subset.}
	\begin{tabular}{l|c|c|c}
	\toprule
		Method &
		Dice (\%) & HD (mm) & GCE \\
		\midrule
		3D U-Net($\times1/2$) & 82.83 & 0.291 & $3.37 \times 10^{-3}$ \\ 
		V-Net & 85.09 & 0.228 & $2.78 \times 10^{-3}$ \\ 
		QuickNAT & 70.52 & 0.710 & $3.55 \times 10^{-3}$ \\	
		FastSurfer &  82.88 & 0.283 & $3.37 \times 10^{-3}$ \\
		E-NeuroNet &  \textbf{85.21} & 0.247 &  $3.06 \times 10^{-3}$   \\
		\bottomrule
	\end{tabular}
	\label{tab:candi}
\end{table}

\begin{table}[!h]
	\centering
	\caption{Comparison of segmentation methods on IBSR-18 dataset.}
	\begin{tabular}{l|c|c|c}
	\toprule
		Method &
		Dice (\%) & HD (mm) & GCE \\
		\midrule
		3D U-Net($\times1/2$) & 82.70 & 0.306 & $3.56 \times 10^{-3}$ \\ 
		V-Net & \textbf{85.27} & 0.206 & $3.03 \times 10^{-3}$ \\ 
		QuickNAT & 70.85 &  0.796 & $3.99 \times 10^{-3}$ \\	
		FastSurfer & 79.67 & 0.423 & $3.71 \times 10^{-3}$  \\
		E-NeuroNet &  \textbf{85.06} & 0.239 & $3.22 \times 10^{-3}$ \\
		\bottomrule
	\end{tabular}
	\label{tab:ibsr}
\end{table}

\begin{table}[!h]
	\centering
	\caption{Comparison of segmentation methods on BRATS data subset.}
	\begin{tabular}{l|c|c|c}
	\toprule
		Method &
		Dice (\%) &HD (mm) & GCE \\
		\midrule
		3D U-Net($\times1/2$) & 64.24 & 1.369 & $4.89 \times 10^{-3}$ \\ 
		V-Net & \textbf{68.32} & 0.870 & $4.72 \times 10^{-3}$ \\ 
		QuickNAT & 7.05 & 11.911 & $16.43 \times 10^{-3}$\\	
		FastSurfer &  9.21 & 10.574 & $17.82 \times 10^{-3}$ \\
		E-NeuroNet &  64.35 & 1.365 & $4.95 \times 10^{-3}$ \\
		\bottomrule
	\end{tabular}
	\label{tab:brats}
\end{table}

\subsubsection{Sensitivity to Age Distribution}
\label{sec:res_sa_ad}
For this analysis, we utilized 20 T1-weighted images from CANDI dataset, which is the child psychiatric disorder dataset and has the age range of 4-17 years. The age distribution of training dataset is 19-61 years \cite{mindboggle}, which is different than the test dataset, hence this analysis will 
provide the assessment of generalization of our model across age groups as well. 

Table-\ref{tab:candi} shows that E-NeuroNet outperforms the current state-of-the-art FastSurfer by a dice score of $2.3\%$ and supports that our method is less sensitive to change in age distribution. We can also observe that Avg HD and GCE for E-NeuroNet are lesser than FastSurfer, which signify that E-NeuroNet produces more consistent results across different structures across different subjects. This statement is also supported by the boxplot for ADNI (supplementary material) which showed that standard deviation in dice for E-NeuroNet is lesser than FastSurfer. 

Thus E-NeuroNet can be used in clinical setting on the subjects of various age group without any compromise in performance. 

\begin{figure*}[!htbp]
	\centering
	\includegraphics[width=0.8\linewidth]{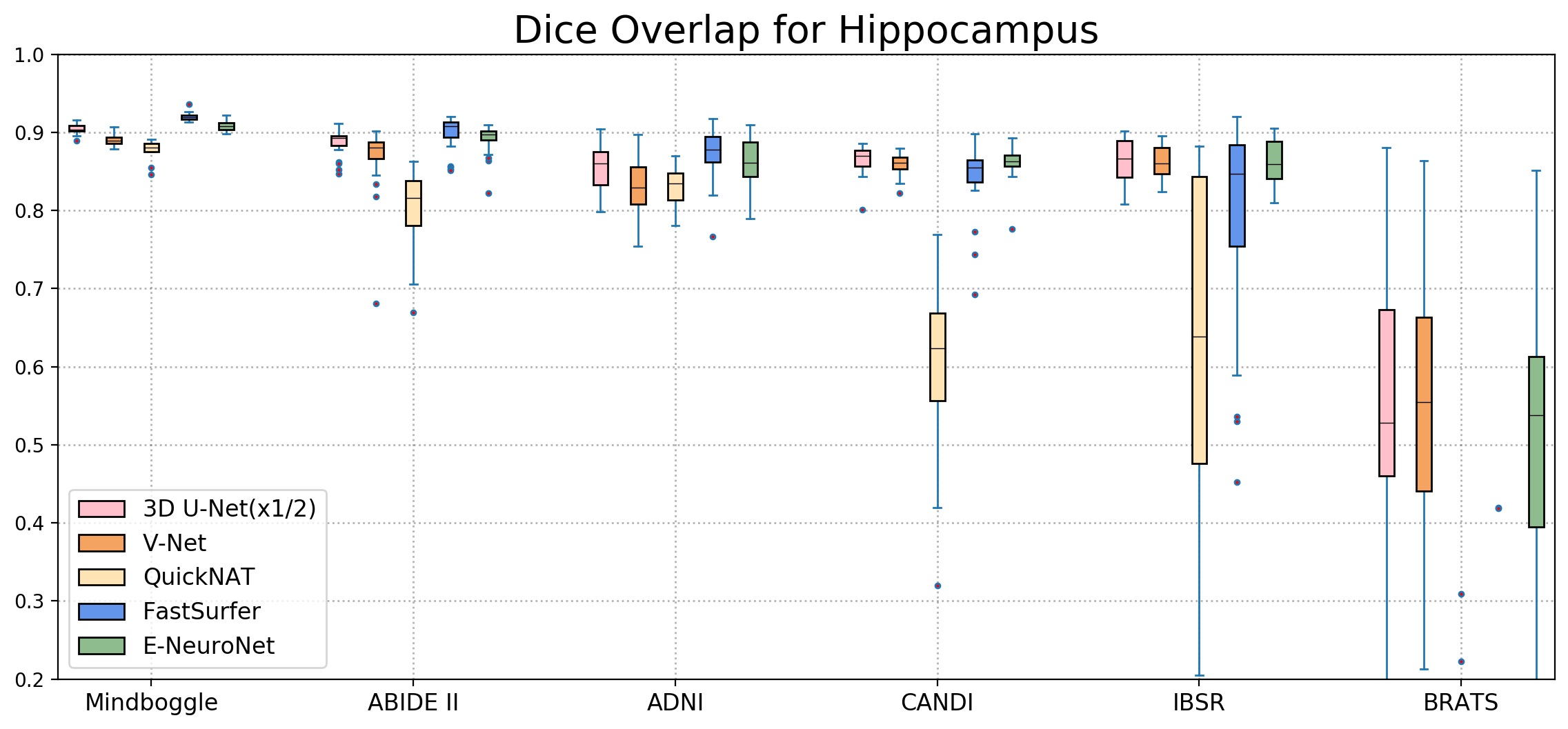}
	\caption{Comparison over all Datasets: Boxplot for average dice overlap for Hippocampus. We averaged the left hemisphere and right hemisphere dice scores for the ease of visualization.}
	\label{fig:boxplot_hippo}
\end{figure*}

\subsubsection{Sensitivity to Image Contrast and Resolution}
\label{sec:res_sa_cr}
For practical utility of the method, it should be robust to changes in image contrast and resolution owing to the changes in scanner types, vendors and properties like field strength. To evaluate this utility, we deployed IBSR-18 dataset, which has a lower contrast and resolution than the training dataset. Lower contrast means lesser gradient information is transferred from the input image to the model  which makes it difficult for the model to segment the individual structures. Lesser resolution again means input image has lesser information to pass it on to the model effecting segmentation performance.

Fig. \ref{fig:segmentedvolumes_ibsr} indicates that slice-based baseline methods, FastSurfer and QuickNAT performance has decreased significantly to segment the structures, mainly because less gradient information is passed to the model. On the other hand 3D methods, are robust to changes in contrast and resolution. This can be accredited to the fact that 3D network learns from the complete 3-dimensional neighbourhood which helps them to understand the context better and accurately predict the output even with lesser input information. 

Table \ref{tab:ibsr} and boxplot Fig. \ref{fig:boxplot_ibsr} support the above discussion by showing that dice score of E-NeuroNet is $5.4\%$ higher than the FastSurfer. The dice scores of E-NeuroNet and V-Net are comparable, but unlike E-NeuroNet, V-Net is memory intensive and a lot of parameters to train and is not consistent across datasets.

\subsubsection{Robustness to Brain Deformation}
\label{sec:res_sa_bd}
We further evaluate the performance of methods for cases when one or more brain structure is deformed due to the conditions like tumor or external damage. Here we use 30 T1-weighted scans from BraTS-2020 dataset having glioblastoma (GBM/HGG) or lower grade glioma (LGG) due to which some part of the brain has been damaged or deformed. This analysis expose the methods to extreme changes in the test samples as compared to training set. 

Fig. \ref{fig:segmentedvolumes_brats} shows that slice-based (2D) methods failed to detect most of the structures whereas 3D methods performed decently. Dice scores of all methods for BraTS are shown in Table \ref{tab:brats}.

Fig. \ref{fig:boxplot_hippo} shows the comparison of all methods for segmentation of Hippocampus in all datasets. It can be inferred from the figure and the above generalization and sensitivity analysis, that once trained, E-NeuroNet can be robustly utilized for varied populations, diagnostic groups and scanners, yielding consistent performance.

\subsection{Comparison with Manual Segmentation}
We evaluated the performance of the baseline methods and E-NeuroNet by considering FreeSurfer segmentation as the ground truth for training all models. Without this consideration, the detailed analysis which we performed would not have been possible. The above analysis helped us understand the behaviour of different methods subject to various conditions. It also helped us understand the advantage of 3D methods over 2D (or 2.5D) slice-based methods. 
Here, we compared the segmentation generated by all methods against expert-labelled manual segmentation. Table \ref{tab:ibsr_manual} shows that dice of E-NeuroNet and V-Net is better than FreeSurfer when compared with manual segmentation. On the other hand, dice score of FastSurfer and QuickNAT is inferior. This suggest that the behaviour of E-NeuroNet and QuickNAT to more human-like and we expect the methods to perform similarly (or even better) even when they are trained on expert-labelled ground truth.

\begin{figure}[!htbp]
	\centering
	\includegraphics[width=0.9\linewidth]{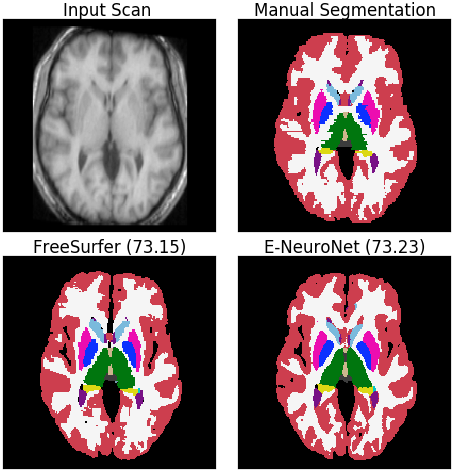}
	\caption{ 
	Comparison of segmentation methods with expert-labelled ground truth on IBSR-18 dataset.}
	\label{fig:segmentedvolumes_ibsr_manual}
\end{figure}


\begin{table}[!h]
	\centering
	\caption{
	Comparison of segmentation methods against IBSR manual annotations}
	\begin{tabular}{l|c|c|c|c}
	\toprule
		Method &
		Dice (\%) &HD (mm) & GCE & CE\\
		\midrule
		3D U-Net($\times1/2$) & 78.34 & 0.399 & $3.91 \times 10^{-3}$ & 0.45\\ 
		V-Net & \textbf{80.31} & 0.312 & $3.57 \times 10^{-3}$ & 0.40 \\ 
		QuickNAT & 72.61 & 0.607 & $4.21 \times 10^{-3}$ & 0.55  \\	
		FastSurfer &  76.75 & 0.440 & $4.23  \times 10^{-3}$ & 0.42 \\
		FreeSurfer &  79.37 & 0.331 & $3.86 \times 10^{-3}$ & 0.42 \\
		E-NeuroNet &  \textbf{79.92} & 0.353 & $3.69  \times 10^{-3}$ & 0.41 \\
		\bottomrule
	\end{tabular}
	\label{tab:ibsr_manual}
\end{table}

\begin{table}[!h]
	\centering
	\caption{Comparison of methods for annotation efficiency analysis (Fig. \ref{fig:eneuronet2}). E-DA, R-DA and RE-DA are the models trained using Elastic Data Augmentation, Registration-based Data Augmentation and both Registration-based \& Elastic Data Augmentation.}
	\begin{tabular}{l|c|c|c}
	\toprule
		Method &
		Dice (\%) &HD(mm) & GCE\\
		\midrule
		3D U-Net($\times1/2$) & 84.64 & 0.587 & $1.88 \times 10^{-3}$ \\ 
		V-Net & 85.63 & 0.508 & $1.94 \times 10^{-3}$ \\ 
		QuickNAT & 75.76 &  1.102 & $2.26 \times 10^{-3}$ \\	
		FastSurfer & \textbf{88.09} & 0.716 & $1.62 \times 10^{-3}$ \\	
		E-NeuroNet: E-DA & 86.71 & 0.522 & $1.81 \times 10^{-3}$ \\
		E-NeuroNet: R-DA & {87.15} & 0.505 & $1.69 \times 10^{-3}$\\
		E-NeuroNet: RE-DA & \textbf{87.36} & 0.499 & $1.65 \times 10^{-3}$ \\
		\bottomrule
	\end{tabular}
	\label{tab:ae}
\end{table}

\subsubsection{Manual Correction Effort}
\label{sec:res_mce}

In this experiment, we assume that the final goal of segmentation is to generate the high quality expert-labelled annotations. To achieve this, the segmentation output of the model has to be fine-tuned manually by the expert. 

Under this assumption, we try to quantify the manual effort required to correct the segmentation predicted by the models. We use the ``Correction Effort" (CE) as the metric to quantify the effort.

\begin{equation}
CE =  \frac{False \; Positives + False \; Negatives}
{True \; Positives + False \; Negatives}
\end{equation}

A lower value of Correction Effort means lesser effort would be required by the annotator. Table  \ref{tab:ibsr_manual} shows that the correction effort required by E-NeuroNet is lesser than FreeSurfer and FastSurfer.

\subsection{Annotation Efficiency Analysis}
\label{sec:res_ae}

In this experiment, the novel registration-based data augmentation technique described in Sec. \ref{sec:method_lbs_ael} was utilized for training E-NeuroNet architecture. The IXI-581 was deployed as the unlabelled dataset for data augmentation and Mindboggle's NKI-RS-22 and OASIS-TRT-20 datasets as the labelled ones (making a total of 42) for training the model. The remaining 59 images from Mindboggle dataset were used for testing. We chose IXI for data augmentation because of its large size and ability to incorporate huge variance in the segmentation model. 
To make this experiment even more challenging, the training and testing of the model was performed on datasets with distinct age distribution. 
The training dataset consists of younger samples (NKI-RS-22 and OASIS-TRT-20) and testing dataset consisted of relatively older age subjects.

For this analysis also, we compared the proposed E-Neuronet against the 3D U-Net($\times1/2$), V-Net, QuickNAT and FastSurfer methods. All these methods along with proposed E-NeuroNet have been trained using the same training set.

Table-\ref{tab:ae} shows that the E-NeuroNet model trained using registration-based data augmentation performs better than the model trained using elastic deformation data augmentation on Mindboggle 59 test images. This was expected because test dataset has different age distribution than the training set and elastic data augmentation only provides deformations correlated to the training dataset. This study also demonstrates that the registration-based data augmentation can be very helpful in cases, where we have very less high-quality labels available for rare health conditions. More detailed study to explore the full potential of this data augmentation method will be taken up as future work.


\section{Conclusion}
In this work, we have proposed and systematically evaluated E-NeuroNet, a supervised residual learning-based method for volumetric parcellation of brain MR images. 
The proposed network utilizes an efficient fully 3D convolution based residual multi-branch architecture along with addition based skip-connections, for performing accurate 3D segmentation of brain structures.
We have demonstrated that the proposed 
E-NeuroNet has significantly better performance than other deep learning-based methods, both in terms of quality of segmentation and the evaluation time. The proposed E-NeuroNet, despite being fully 3D model, has significantly fewer trainable parameters, lesser memory requirement, and generates anatomical segmentation results under 1 second on GPU and 45 seconds on CPU (Table-\ref{tab:seg_comp}). It also performs better than other deep learning methods on  unseen datasets (providing better generalizability) belonging to different diagnostic groups (Tables-\ref{tab:abide}, \ref{tab:adni}), age distribution (Table-\ref{tab:candi}) and scanner properties (Table-\ref{tab:ibsr}).
This work also demonstrates leveraging unannotated dataset for data augmentation during training for achieving annotation efficiency. This is a significant advantage in medical imaging applications, where generating high-quality annotations is expensive.


\bibliographystyle{cas-model2-names}

\bibliography{references}

\end{document}